\documentclass{article}

\usepackage{arxiv}

\usepackage[utf8]{inputenc} 
\usepackage[T1]{fontenc}    
\usepackage{natbib}         
\usepackage{hyperref}       
\usepackage{url}            
\usepackage{booktabs}       
\usepackage{longtable}      
\usepackage{array}          
\usepackage{colortbl}       
\usepackage{amsfonts}       
\usepackage{amsmath}
\usepackage{nicefrac}       
\usepackage{microtype}      
\usepackage{xcolor}         
\definecolor{CiteGreen}{HTML}{0B5247}       
\definecolor{RefBordeaux}{HTML}{9B2D42}     
\hypersetup{colorlinks=true, citecolor=CiteGreen, linkcolor=RefBordeaux, urlcolor=CiteGreen}
\usepackage{graphicx}
\usepackage{wrapfig}        
\usepackage{listings}       
\usepackage{tcolorbox}
\usepackage{enumitem}
\usepackage{cleveref}       
\usepackage{fontawesome5}   
\usepackage{authblk}        
\usepackage{placeins}       

\renewcommand\Affilfont{\normalfont\small}
\makeatletter
\renewcommand\AB@affilsepx{\quad\protect\Affilfont}   
\makeatother
\tcbuselibrary{skins,breakable,listings}
\definecolor{PromptBackground}{HTML}{FAF0E0}   
\definecolor{PromptFrame}{HTML}{9E5831}        
\definecolor{OutputBackground}{HTML}{F4F7FB}   
\definecolor{JsonKey}{HTML}{1F4E9A}
\newcommand{\jk}[1]{\textcolor{JsonKey}{"#1"}}           
\tcbset{llmbox/.style={enhanced, breakable, colframe=black, coltitle=black, boxrule=0.5pt, arc=2mm,
  fonttitle=\bfseries, left=2mm, right=2mm, top=1.5mm, bottom=1.5mm, before skip=8pt, after skip=8pt,
  listing only}}
\newtcblisting{promptbox}[1]{llmbox, colframe=PromptFrame, coltitle=PromptFrame,
  colback=PromptBackground, colbacktitle=PromptBackground, title={#1},
  listing options={basicstyle=\footnotesize\ttfamily, columns=fullflexible, keepspaces=true, breaklines=true,
    breakatwhitespace=true, breakautoindent=true, breakindent=1.5em, showstringspaces=false, upquote=true,
    aboveskip=0pt, belowskip=0pt, frame=none, escapeinside={(*}{*)}}}
\newtcblisting{outputbox}[1]{llmbox, colback=OutputBackground, colbacktitle=OutputBackground, title={#1},
  listing options={basicstyle=\scriptsize\ttfamily, columns=fullflexible, keepspaces=true, breaklines=true,
    breakatwhitespace=true, breakautoindent=true, showstringspaces=false, upquote=true,
    aboveskip=0pt, belowskip=0pt, frame=none, escapeinside={(*}{*)}}}

\newif\ifshowinteractive \showinteractivetrue

\title{Is Holm Correction the New ``Delve''? Tracing AI Influence on Research Design in ICLR Submissions}

\renewcommand{\shorttitle}{\small Is Holm Correction the New ``Delve''? Tracing AI Influence on Research Design in ICLR Submissions}
\renewcommand{\headeright}{}   
\renewcommand{\undertitle}{}   

\author[1,2]{Mona Schirmer}
\author[1,3]{Edward Eichhorn}
\author[2]{Metod Jazbec}
\author[4]{Eric Nalisnick}
\author[1,5]{Michael Muthukrishna}
\affil[1]{\mbox{New York University}}
\affil[2]{\mbox{University of Amsterdam}}
\affil[3]{\mbox{University of T\"ubingen}}
\affil[4]{\mbox{Johns Hopkins University}}
\affil[5]{\mbox{London School of Economics}}

\date{%
  {\color{black}\faGithub}\ \href{https://github.com/monasch/ai-influence-iclr}{Code}%
  \qquad
  {\color{black}\faGlobe}\ \href{https://monasch.github.io/blog/ai-influence-on-iclr-submissions/}{Blog}%
  \thanks{This paper complements our blog post, published on December 2, 2026.}%
}

\begin{document}

\maketitle

\begin{abstract}
  LLMs now assist with every stage of AI research, from ideation and implementation to literature search and writing, and fully automated AI scientists seem within reach. But to what extent do LLMs already shape the choices of human researchers? We extract the research idea (problem, method, and evaluation) of all 100K papers submitted to ICLR from 2017 to 2027 and track how the toolkit researchers use to solve technical challenges evolves over time. Surprisingly, decades-old statistical techniques such as Holm correction spiked in 2027 as sharply as recent breakthroughs like agent harnesses. Unlike 99\% of spiking tools in past years, however, 30\% of tools in 2027 cannot be traced to a recent paper that popularized them, suggesting that LLMs recommended them. We find that the 28 tools that don't originate from recent work are a core contribution in 10\% of the papers that use them. Our findings suggest that LLMs already heavily influence evaluation practices and are beginning to shape the design of new methods.
\end{abstract}

\section{Introduction}
\label{sec:ai-assistance}

Since ChatGPT was released in November 2022, LLMs have become part of how researchers work, causing conspicuous changes in academic writing. Researchers started using ChatGPT to correct grammar, rephrase paragraphs, and cowrite entire sections. This left a trace in the vocabulary used in scientific writing~\citep{kobak2025delving}. Certain style words like ``delve,'' ``potential,'' and ``significant'' suddenly increased in frequency. The surge in these ChatGPT-style words came close to the spike in vocabulary associated with major research trends, such as ``COVID'' in biomedical research in 2020.

Today, LLMs can do much more than help us write. LLMs now perform well at most skills an AI researcher needs, including writing, coding, literature search, and mathematics. We briefly review the timeline along which LLMs acquired key research capabilities: Writing assistance started with ChatGPT in November 2022. A major leap in coding came with the release of Claude 3.5 Sonnet in June 2024, a model that could solve nearly 50\% of real-world GitHub issues on SWE-bench. An early command-line coding agent, Claude Code, was released in May 2025, and its update in October 2025 made it the new default for developers and AI researchers. Faithful literature research became possible with OpenAI Deep Research in February 2025. Olympiad-level mathematics benchmarks became saturated throughout 2025, and lastly, a Millennium Prize Problem that had puzzled mathematicians for decades was solved by OpenAI agents in September 2026. 

Combining all of the above skills and producing research papers end-to-end has emerged as a new research direction in AI. The goal is a fully autonomous AI scientist that generates research ideas~\citep{si2025novel,baek2025researchagent,artiles2026alien,ghafarollahi2025sciagents}, tests research hypotheses~\citep{huang2025popper,gottweis2025coscientist,schmidgall2025agentlab}, and iteratively improves its own research pipeline~\citep{lu2024aiscientist,nam2026scientisttwo}. This line of work seeks to use AI to do research, but does not quantify to what \emph{extent} it is already in use.

In this paper, we ask how LLMs are influencing AI research \emph{today}. Do LLMs change what problems we choose, which methods we propose, and how we evaluate them? We analyze all papers submitted to ICLR from 2017 to 2027 and extract each paper's research idea (problem, method, and evaluation). Investigating the technical tools authors use in their methods, we measure \emph{excess usage}: how much more often a technique shows up than past trends would predict. Surprisingly, old statistical tools such as the Holm correction spike this year as sharply as state-of-the-art methods. Analyzing citation networks, we find that these techniques cannot be traced back to a line of work that popularized them, suggesting that LLM assistance popularized them in the first place. Our contributions are as follows: 
\begin{itemize}
  \item In \Cref{sec:extraction}, we detail a taxonomy of AI research ideas. Applying this taxonomy to ICLR, we obtain a corpus of structured research ideas spanning 11 years and 92K papers. 
  \item We combine excess statistics (\Cref{sec:excess-measure}) with citation analysis (\Cref{sec:tracing_origin}) to identify a set of techniques that spike in 2027 but do not originate from recent work, forming a candidate set of LLM-suggested tools. 
  \item Since many of these tools are inferential statistics procedures, we analyze statistical reporting practices (\Cref{sec:stat-inference}) over time and find (i) an increase in statistical reporting that (ii) can favor tools that were less common in previous years.
\end{itemize}

\section{Methodology}
\label{sec:methodology}
To study whether LLMs influence how research is done, not only how it is written, we look at the research idea behind each paper rather than at its wording. We extract the problem, method, and evaluation of papers submitted to ICLR between 2017 and 2027, with a focus on the technical tools each method uses (\Cref{sec:extraction}). Following the idea of excess vocabulary, we then identify tools whose use rises well above what their recent trend predicts (\Cref{sec:excess-measure}).

\subsection{Extracting research ideas from 11 years of ICLR}
\label{sec:extraction}

\paragraph{The data} We base our analysis on the main papers of all ICLR submissions from 2017 to 2027. We collect them from OpenReview, yielding a corpus of 98,657 papers that covers 99.83\% of all submissions with a PDF on OpenReview, i.e., accepted, rejected, withdrawn, and desk-rejected papers as well as the ICLR 2027 submissions still under review. We extract the text of the main paper, discarding the appendix as well as all submissions that only have an abstract. Please refer to \Cref{app:corpus} for dataset statistics. 

\begin{wrapfigure}[19]{r}{0.45\linewidth}
  \centering
  \vspace{-\baselineskip}
  \includegraphics[width=\linewidth]{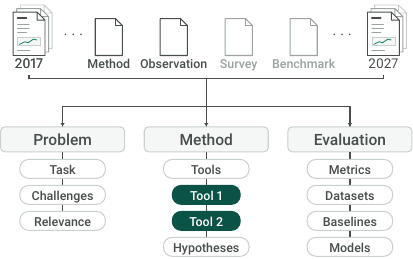}
  \caption{Taxonomy extracted from ICLR papers: For every ICLR submission since 2017, we prompt Claude Haiku 5.5 to extract the paper's problem, method, and evaluation framework, each broken down into finer elements. Our analysis focuses on \emph{tools}, the techniques that a paper combines to form its method.}
  \label{fig:extraction}
\end{wrapfigure}

\paragraph{A taxonomy of research ideas} Next, our goal is to extract the research idea of each paper in a structured format (see \Cref{fig:extraction}). In AI research, there are arguably four types of papers:
\vspace{-0.5\baselineskip}
\begin{itemize}
  \setlength{\itemsep}{0pt}
  \item \emph{method} papers propose a technical contribution such as a new algorithm,
  \item \emph{observation} papers examine empirical or theoretical findings about existing models,
  \item \emph{dataset or benchmarking} work contributes new datasets or unified comparisons,
  \item \emph{survey} papers synthesize existing literature.
\end{itemize}

We focus on the extraction of research ideas of method and observation papers, as these propose novel ideas instead of re-evaluating existing work. For these two paper types, we use an LLM to extract a structured summary of their research ideas. Following~\citet{baek2025researchagent}, we define a research idea as consisting of three components: a \emph{problem}, a \emph{method} to solve the problem, and an \emph{evaluation framework} to assess how well the method has solved the problem at hand. We dissect each of these into granular items as illustrated below. 

We break each problem down into a \emph{task} (e.g., mathematical reasoning), \emph{challenges} (e.g., vanishing gradients), and \emph{relevance} (e.g., reward hacking risks misalignment). Importantly, we extract the method of a paper as a list of \emph{tools}. In doing so, we assume that a novel method can be represented as a combination of old and new techniques. To give an example, the Transformer paper's~\citep{vaswani2017attention} tools are scaled dot-product attention, self-attention, multi-head attention, position-wise feed-forward network, positional encoding, etc. Besides testing a new combination of tools, a paper may formulate \emph{hypotheses}, which are typically the core contribution of observation papers. An example of a hypothesis in an observation paper is that generative models assign high likelihood to their training data \citep{nalisnick2019deep}. The components of an evaluation framework are \emph{metrics} (e.g. accuracy), \emph{datasets} (e.g. GSM8K), \emph{baselines} (e.g. DoRA), \emph{underlying models} (e.g. Qwen2.5-7B-Instruct). See the full extraction prompt and the Transformer few-shot example in \Cref{app:extraction}.

\begin{figure}[t]
  \centering
  \includegraphics[width=\textwidth]{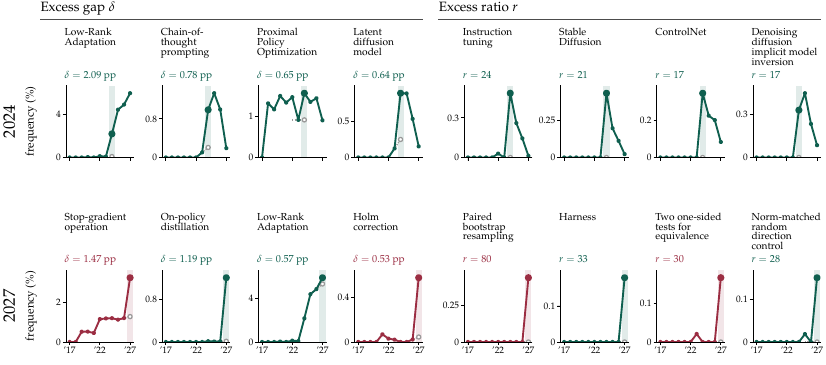}
  \caption{Frequencies over the years of the top tools at ICLR 2024 (top) and 2027 (bottom), by gap $\delta$ (left) and ratio $r$ (right). Excess tools are characterized by a frequency in the given year (large dot) that exceeds the linear extrapolation from the two previous years (gray line and dot). Tools discussed in the text are shown in red. In 2024, excess tools reflect trends, whereas in 2027 they also include standard deep-learning (stop-gradient) and statistical techniques (e.g., Holm correction).}
  \label{fig:excess-top}
\end{figure}

\paragraph{A corpus of research ideas} We use Claude Haiku 5.5 (high effort, thinking enabled) via the Anthropic API to process each paper independently. The model reads the paper, classifies it into one of the four paper types, and, for methods and observation papers, extracts the research idea using the structure above. This results in a corpus of 92K idea triplets covering on average 10.2 tools, 1.6 hypotheses, 6.5 metrics, 5.0 datasets, 6.4 baselines, and 3.0 underlying models per paper (see \Cref{app:extraction-results} for extraction statistics and examples). To match the same tools referenced by Haiku 5.5 differently across papers (e.g., LoRA vs.\ Low-Rank Adaptation vs.\ LoRA Module), we embed the tools' names and their one-sentence definitions using the Qwen3-Embedding-4B sentence embedding model~\citep{zhang2025qwen3embedding}. We merge tool clusters with average cosine similarity of at least 0.85 together, resulting in a total of 614K tools over the 11 submission cycles (\Cref{app:tool-clustering} details the clustering).

\subsection{Measuring excessive use of tools}
\label{sec:excess-measure}

To examine how LLMs are used for idea generation in AI research, we compare the problem--method--evaluation triplets extracted from papers published before and after the widespread adoption of LLMs. In this paper, we focus on the method: specifically, \textbf{whether the set of techniques researchers combine to solve a problem has shifted}. LLMs likely also affect how researchers choose problems, formulate hypotheses, and design evaluations. Our methodology could be extended to detect those changes too, which we leave for future work.

\paragraph{Excess statistics} Since it has been shown that in scientific writing, LLM usage can be quantified by a sudden spike in \emph{excess vocabulary} such as ``delve'' or ``crucial''~\citep{kobak2025delving}, we too use excess statistics to quantify the impact of LLMs on a paper's tool set. We track annual tool usage and identify shifts relative to prior years.

Concretely, for every tool $m$ at time $t$ (conference year, e.g., 2027), we compare the actual observed frequency $p_t(m)$, i.e., the share of papers in year $t$ that use $m$, with a counterfactual frequency $q_t(m)$ based on the linear extrapolation of previous years. As in~\citet{kobak2025delving}, we use a simple, conservative linear extrapolation for the counterfactual frequency, $q_t(m) = p_{t-1}(m) + \max(0, p_{t-1}(m) - p_{t-2}(m))$. A large difference between $p_t(m)$ and $q_t(m)$ indicates an excess use of tool $m$. Two metrics are used to reveal excess tools:
\begin{enumerate}[leftmargin=*]
  \item \emph{Excess gap} is the absolute difference between the observed and counterfactual frequency
  \[
    \delta_t(m) = p_t(m) - q_t(m).
  \]
  \item \emph{Excess ratio} is the ratio of the observed to the counterfactual frequency
  \[
    r_t(m) = \frac{p_t(m)}{q_t(m)}.
  \]
\end{enumerate}

For example, an excess gap of $\delta_t(m) = 0.05$ means the share of papers using the tool is 5 percentage points larger than expected. An excess ratio of $r_t(m)=10$ means the share of papers is 10 times higher than expected. The gap measures larger shifts affecting many papers, while the ratio can detect changes in a few papers only: The excess ratio flags increases in tools with low $p_t(m)$, e.g., an observed frequency of $p_t(m)=0.001$ vs.\ an expected frequency of $q_t(m)=0.0001$ has a high ratio of 10 but only a small gap of 0.0009.

\section{Results}
\label{sec:results}
In most years, the tools whose use spikes at ICLR follow a recent breakthrough paper. We first identify the tools that spike in each cycle and find that 2027 is different: alongside new techniques, decades-old statistical procedures rise sharply (\Cref{sec:excess-over-years}). Tracing the references of each spiking tool, we show that many of these increases cannot be attributed to recent work (\Cref{sec:tracing_origin}), yielding a set of tools whose spikes we attribute to LLM suggestions. We then examine the role each of these tools plays in the papers that use it (\Cref{sec:tool-contribution}). Finally, focusing on statistical inference techniques (\Cref{sec:stat-inference}), we find that overall statistical reporting tripled.

\subsection{Excess tool usage over years}
\label{sec:excess-over-years}

\paragraph{Excess tools reflect AI literature trends until 2026} \Cref{fig:excess-top} shows the top excess tools by excess gap and excess ratio in ICLR 2024. In this first ICLR cycle after the release of ChatGPT in November 2022 (submission deadline 09/2023), we can rediscover the main trends at the time, such as \emph{low-rank adaptation}~\citep{hu2022lora} or \emph{chain-of-thought prompting}~\citep{wei2022chain}. \Cref{app:excess-years} plots top excess tools for every year from 2019 to 2027. Up to 2026, the top excess tools are very intuitive to anyone familiar with the field.

\begin{figure}[b]
  \centering
  \includegraphics[width=\textwidth]{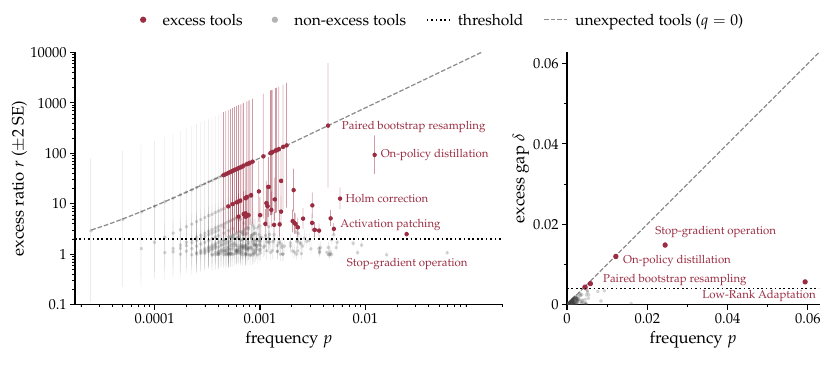}
  \caption{Tool frequency vs.\ excess ratio $r$ (left) and excess gap $\delta$ (right) in 2027. Tools count as excess tools (red) if the lower end of their $\pm 2$ SE bar lies above the threshold (dotted line) of $r = 2$ (left) or $\delta = 0.004$ (right). Tools that were absent in the two previous years ($q = 0$) lie along the dashed line.}
  \label{fig:excess-selection}
\end{figure}

\paragraph{Decades-old statistical procedures spike in the 2027 cycle} 2026 research trends such as \emph{harness} and \emph{on-policy distillation} are among the steepest growing methods in the 2027 ICLR submissions. Surprisingly, however, \emph{Holm correction}, \emph{bootstrap resampling}, and \emph{two one-sided tests for equivalence} exhibit comparable growth rates to frontier techniques (\Cref{fig:excess-top}, bottom row). Unlike novel methods, these procedures are decades old and not necessarily core components to the field. Recent advances in AI offer no evident explanation for their sudden rise in adoption. The top 100 tools include many other statistical procedures and long-established tools (see \Cref{app:excess-list} for the complete list). We verify this result by bypassing the tool extraction from \Cref{sec:extraction} and instead counting raw word frequencies in the main text of each paper (\Cref{app:excess-vocabulary}). We again find an unusually large number of statistical inference terms in 2027 (\Cref{fig:vocab-top-2027}), part of a broader break in pattern as excess vocabulary shifts from new models to standard AI terms (\Cref{fig:vocab-shares}) in 2027.

\begin{figure}[t]
  \centering
  \includegraphics[width=\textwidth]{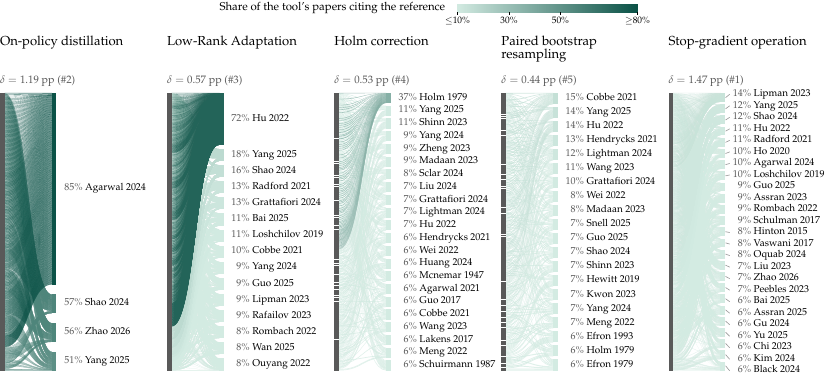}
  \caption{Most shared references among 2027 papers using the five excess tools with the largest excess gap. Each Sankey plot links tool-using papers (left) to their top references (right). Link color shows the share of papers citing a reference, from few (light green) to most (dark green). The vertical space a reference occupies on the right shows how concentrated the reference pool is: each plot includes only the top references jointly accounting for 5\% of links, so a few wide bands mean the field relies on a small shared set, while many thin bands indicate a large pool spanning distinct literature streams. Three of the five tools (Holm correction, paired bootstrap resampling, and stop-gradient operation) do not originate from recent work.}
  \label{fig:sankeys}
\end{figure}

\paragraph{Defining a set of excess tools}
We call a tool an \emph{excess tool} if its excess gap exceeds 0.004, $\delta_t(m) > 0.004$, or if it is used in significantly more than twice as many papers as expected, that is, if the lower bound of the two-standard-error interval of its ratio exceeds 2. Unlike the excess gap, the ratio can be large even if the tool is used in only a handful of papers. For example, a tool observed in 3 papers against an expected 1 yields the same ratio of 3 as one observed in 300 against an expected 100. To distinguish trends from noise, we therefore use the lower bound of this interval as the cutoff criterion (\Cref{app:excess-selection}). This excludes the first tool in our example (interval: $[0.3, 30]$) but retains the second (interval: $[2.4, 3.8]$). \Cref{fig:excess-selection} shows the cutoffs for 2027, which yield 94 excess tools. The corresponding figures and lists of excess tools for all years are given in \Cref{app:excess-selection,app:excess-list}.

\subsection{Tracing the source of the excess use}
\label{sec:tracing_origin}

Something must have prompted many authors to use or study a certain technique. We next ask where the spark of tool use comes from. If it is caused by standard trends in the literature, we should be able to track it back to a few breakthrough papers. Note that this argument holds not only for newly developed techniques (e.g., LoRA~\citep{hu2022lora}), but also for old techniques that are rediscovered, for example by papers advocating for better statistical evaluations \citep{bowyer2025clt}. If the tool seemingly appears from ``nowhere,'' it is an indicator that LLMs have popularized its use.

\newpage
\begin{wrapfigure}{r}{0.4\textwidth}
  \centering
  \vspace{-1.2em}
  \includegraphics[width=0.4\textwidth]{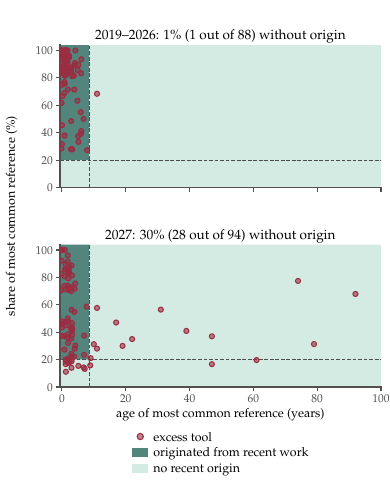}
  \caption{Origin of all excess tools in recent work, for 2019--2026 (top) and 2027 (bottom). Before 2027, most excess tools originate from a reference that is less than 9 years old and shared by at least 20\% of papers (dark green), whereas in 2027, 30\% of excess tools fall outside this age--share quadrant.}
  \label{fig:origin-quadrant}

\end{wrapfigure}

\paragraph{Citation overlap} To trace the source of tool use, we analyze the overlap of references among all papers using the same excess tool. Concretely, if most papers using a tool cite the same paper, we can assume that this base paper inspired the use of the technique. If there is no overlapping literature of recent work, the sudden spike of tool use cannot be explained by the stream of literature alone, which is a strong indicator that AI assistance has popularized it.

\paragraph{Top excess tools cannot be attributed to research trends} The Sankey plots in \Cref{fig:sankeys} display citation links from the tool-using papers (left) to their references (right) for the five excess tools with the largest excess gap. The plot distinguishes trends from potential LLM suggestions: Some excess tools are clearly attributed to recent breakthroughs, as most papers share the same set of \emph{recent} references (e.g., the \emph{on-policy distillation} stream sparked by~\citet{agarwal2024onpolicy}). Remarkably, some excess tools cannot be attributed to a clear recent stream of literature.

\paragraph{Identifying a set of LLM-suggested tools} Next, we use the existence of a recent work that introduced a tool to separate recent trends from potentially AI-suggested tools without a clear origin. To do so, we identify the most common reference across papers using a given excess tool, and record its age and the share of these papers citing it. \Cref{fig:origin-quadrant} plots this share against the reference's age for all excess tools in 2019--2026 (top) and 2027 (bottom). For 99\% of excess tools up to 2026, the top shared reference is less than 9 years old and cited by at least 20\% of the papers using the tool. In stark contrast, 2027 is dominated by old top references or little citation overlap: 30\% (instead of 1\%) fall outside the 9-year and 20\% cutoffs and cannot be attributed to a recent work. We call this set of 2027 excess tools \emph{non-attributable excess tools}. A complete list is in \Cref{app:excess-outside}.

\subsection{How essential are non-attributable tools to the paper's contribution?}
\label{sec:tool-contribution}

We next ask how important the role of potentially AI-suggested tools is in each paper. If these tools were of high importance, this might suggest that AI is already heavily influencing how researchers solve problems. In contrast, a smaller part of the contribution or a part of the evaluation suggests that ideas for problem solving are not ``sampled'' from a model, but that the model assists in smaller subproblems of the research question.

We pick the 28 excess tools of 2027 that cannot be attributed to a recent set of shared literature as of \Cref{sec:tracing_origin}. Claude Opus 5.5 agents are tasked to read each of the 2,334 affected submissions and annotate the role of the tool in the paper: \emph{Evaluation} (e.g., confidence interval, significance test), \emph{minor contribution} (e.g., training trick, default loss function), or \emph{major contribution} (e.g., new training paradigm, calibration procedure to control error rates).

\begin{figure}[t]
  \centering
  \includegraphics[width=\textwidth]{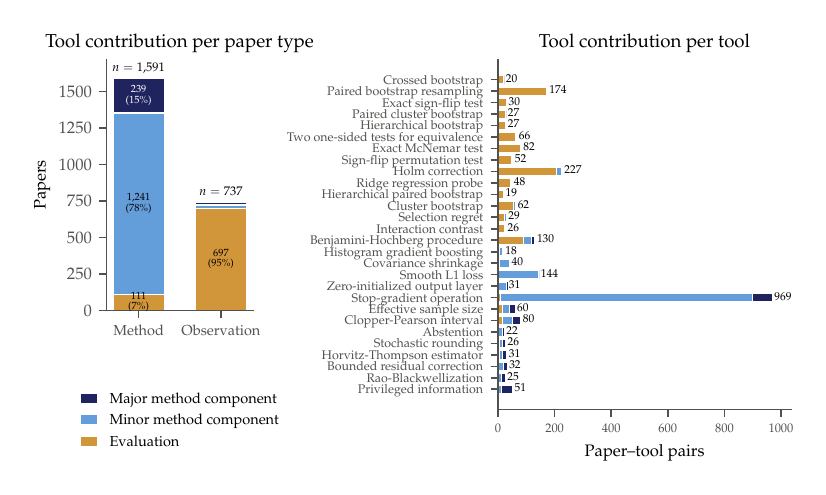}
  \caption{Role of excess tools per paper type (left; a paper using several of the tools counts once, under its most central role) and per tool (right; number of paper--tool pairs). The figure covers the 2,334 ICLR 2027 papers that use at least one of the 28 excess tools of 2027 that cannot be attributed to a recent shared reference (the tool's most common reference is cited by fewer than 20\% of its papers or is more than 8 years old). Theory papers are assigned to method or observation by their extraction label, and the 12 pairs where the paper does not actually use the tool are excluded.}
  \label{fig:tool-contribution}
\end{figure}

\paragraph{Excess tools are mainly used in evaluation or as minor method components} \Cref{fig:tool-contribution} shows tool contribution per paper type (left) and per tool (right). Roughly two thirds of affected papers are proposing a method, while one third are reporting observations. Intuitively, excess tools in observation papers are mostly used for evaluation (95\%). For method papers, in 78\% of cases they are only a minor contribution to the overall method---driven by the stop-gradient operation---and in 15\% a core contribution. The tools most often used as a major contribution are \emph{privileged information} and \emph{Rao-Blackwellization}. Statistical excess tools are also used in method papers as a core part of the methodology: Examples include a paper proposing a grouped version of the Benjamini-Hochberg procedure for multiple-testing correction or a monitoring paper using Holm correction to maintain risk guarantees. Overall, this suggests that the impact of LLMs on tool choices goes beyond statistical evaluation alone and also affects the design of new methods.

\subsection{Deep dive: the rise of statistical reporting practices}
\label{sec:stat-inference}

Inferential statistics are prominent among the tools that cannot be attributed to recent work: 16 of the 28 non-attributable excess tools are inferential statistical procedures, including the Holm correction and the bootstrap. We therefore examine statistical reporting practices in ICLR submissions in more detail. Because significance tests and confidence intervals are frequently reported as part of the evaluation rather than the method, a paper is counted as using a procedure if the procedure is listed either as a tool or as an evaluation metric. Procedures are identified by matching the tool clusters and metric names against 24 families of inferential statistics, including significance tests, multiple-testing corrections, confidence intervals, resampling methods, and effect sizes.

\begin{figure}[t]
  \centering
  \includegraphics[width=\textwidth]{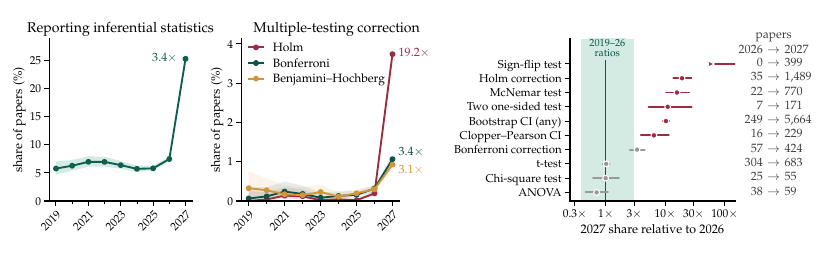}
  \caption{Statistical reporting practices in ICLR submissions. Overall, the share of papers naming a statistical inference procedure rises from 7.5\% in 2026 to 25.3\% in 2027 (left). Among multiple-testing corrections, the Holm correction grows 19-fold, whereas the Bonferroni and Benjamini--Hochberg corrections grow about 3-fold (middle). Established procedures such as the t-test, the chi-square test, and ANOVA do not grow, while previously rarely used tests such as the sign-flip test rise well beyond every earlier year-on-year change (right, shaded green).}
  \label{fig:stat-inference}
\end{figure}

\paragraph{Inferential statistics rise, but unevenly across procedures} From 2019 to 2025, the share of ICLR papers that report inferential statistics remained stable at 5.7--7.0\%. In the 2027 cycle, it increases to 25.3\%, a 3.4-fold increase over 2026 (\Cref{fig:stat-inference}, left). The increase is, however, far larger for a few procedures. Among multiple-testing corrections (\Cref{fig:stat-inference}, middle), the Holm correction was the least used of the three most common corrections until 2026. In 2027, its share increases 19-fold, to 1,489 papers, whereas the shares of the Bonferroni (3.4$\times$) and Benjamini--Hochberg (3.1$\times$) corrections increase no more than that of inferential statistics overall. As a result, the Holm correction now dominates multiple-testing practice: it is named in 62\% of the papers that correct for multiple testing in 2027, compared with 20\% in 2026. A similar pattern holds for significance tests and confidence intervals (\Cref{fig:stat-inference}, right). The most established procedures show no increase: the shares of the t-test (1.0$\times$) and the chi-square test (1.0$\times$) remain unchanged, and that of ANOVA decreases (0.7$\times$). In contrast, the share of the bootstrap confidence interval increases ten-fold, to more than 5,600 papers, that of McNemar's test 16-fold, while sign-flip tests, absent in 2026, are named in 399 papers. All of these increases lie well outside the range of year-on-year changes observed between 2019 and 2026 (0.4--3.0$\times$).

\section{Related Work}
\paragraph{LLMs producing science.} LLM systems now automate individual stages of research, such as generating ideas \citep{baek2025researchagent,ghafarollahi2025sciagents,gottweis2025coscientist}, validating hypotheses \citep{huang2025popper}, and running experiments and writing reports \citep{schmidgall2025agentlab}, as well as the full pipeline from idea to paper \citep{lu2024aiscientist,yamada2025aiscientistv2,lu2026endtoend}. Closer to our work, several studies compare AI-generated ideas with human ones. These studies find that experts rate LLM ideas as more novel \citep{si2025novel}, but that they are less diverse \citep{si2025novel,tang2026narrow}, over-rely on synthesizing existing work \citep{chen2026gap}, and rarely match what researchers go on to publish \citep{zhong2026ideataste}. These studies prompt LLMs for ideas, whereas we look for their influence in papers that researchers actually submitted.

\paragraph{Tracing LLM influence on science.} Most work on LLM influence measures changes in \emph{writing}, typically by tracking shifts in vocabulary use. Such shifts have been documented in paper abstracts \citep{kobak2025delving,geng2025coevolution,liang2025quantifying}, full papers \citep{siler2026diffusion,holzwarth2026most}, and peer reviews \citep{liang2024monitoring}. In particular, \citet{kobak2025delving} identify excess vocabulary by comparing word frequencies against a counterfactual extrapolated from earlier years, the approach we also use here. Marker words are a moving target, however, as some decline once they are publicly identified \citep{geng2025coevolution}. Beyond vocabulary, LLM use at ICLR has been linked to stronger rhetoric in submissions \citep{qiu2026rhetorical} and to different evaluation criteria in reviews \citep{abdulhai2026distort}. LLM use is also associated with a change in the scientific ecosystem: adopters publish more papers and draw on more diverse prior literature \citep{kusumegi2025production}, and authors with more AI-written text venture more often into fields that are new to them \citep{zheng2026exploration}. In contrast, we study whether LLMs also shape the \emph{content} of research, i.e., which methods papers propose and how they evaluate them, by transferring the excess-frequency approach from words to \emph{tools}.

\section{Discussion}
\label{sec:discussion}

In this paper, we showed that, coinciding with the growing use of LLMs in research, a set of long-established tools has re-entered the mainstream literature. Their spike is as large as that of recent research breakthroughs. The effect spans a variety of tools, but is strongest for mathematically involved tools that are easy to plug in, such as hypothesis tests or loss functions. As AI advances, we may see this trend continue up the ladder of abstraction: having moved from the words we write to the low-level tools we use, it may next affect higher-level concepts, such as the kinds of research questions we ask.

Our results open up new questions, two of which stand out: why are we seeing this effect, and is it a good thing? The answer to the second depends on the first, and on what other consequences the same mechanism may have. We think the answers lie in the tension between two narratives, monoculture and multiplicity~\citep{gorecki2025monoculture}: does the use of LLMs push science towards uniformity or towards variety?

\paragraph{Monoculture} In the arguably worst-case scenario, this year's tool spike is a symptom of an underlying mechanism driving science towards a monoculture: researchers' ideas converge on a narrow, homogeneous set, and minority ideas with potential for great innovation are crowded out. This interpretation has supporting evidence in adjacent settings: using AI for creative writing reduces the overall diversity of stories~\citep{doshi2024generative}, and using AI tools in natural science research shrinks the collective volume of scientific topics studied~\citep{hao2026aitools}. For tool use in AI research, this scenario suggests that researchers ask the same few models how to solve the problem at hand, i.e., which tools to use. Biases from model training could overrepresent certain techniques (e.g., Holm correction as a multiple-testing correction), and new papers entering the training data would reinforce this bias, slowly concentrating the probability mass of generative language models on a limited set of techniques. Importantly, although papers using these tools may address fundamentally different problems, if the ways they solve them converge, it may limit overall scientific imagination~\citep{zhang2026renaissance,traberg2026monoculture}.

\paragraph{Multiplicity} In the second scenario, using LLM assistance broadens a researcher's knowledge base by exposing them to tools outside their expertise. LLMs lower the barrier to methods that are barely accessible to the researcher and would require a knowledgeable colleague outside the lab or considerable time to learn. The suggested tools may suit the problem at hand better. Under this scenario, certain tools are overrepresented because LLMs resurface older work that was lost in the research canon (e.g., Holm correction from 1979) and overshadowed by better-known alternatives (e.g., Bonferroni correction). Such rediscoveries increase research diversity and may offer better solutions: Holm correction, for instance, is less conservative than Bonferroni. However, multiplicity has drawbacks too. First, it can lead to arbitrariness: researchers can try tools until one works, e.g., switching statistical tests until results become significant, which risks a culture of p-hacking. Second, AI can diversify each researcher's work by sampling beyond their own knowledge, yet collectively shrink the overall knowledge pool if the same tools are suggested to everyone~\citep{doshi2024generative}.

{
\small
\bibliographystyle{plainnat}
\bibliography{references}

\clearpage
}

\appendix
\crefalias{section}{appendix}\crefalias{subsection}{appendix} 

\section{ICLR corpus}
\label{app:corpus}

Our corpus contains 99.83\% (98{,}657 of 98{,}829) of the ICLR 2017--2027 submissions with a PDF on OpenReview. The missing 0.17\% (172 papers) are due to a broken PDF link (13 papers), a failed text extraction from the PDF (119 papers), the model refusing to extract the research idea because of biosecurity-related content (5 papers), or an invalid LLM extraction that assigned none of the four paper types (35 papers). These missing papers are distributed across years, accounting for a negligible share of 0.08\% to 0.82\% of a given year. \Cref{tab:corpus-size} lists the number of submissions per year and acceptance decision.
 
\providecommand{\pct}[1]{{\scriptsize\textcolor{gray!60}{#1\%}}}
\begin{table}[h!]
  \caption{ICLR corpus: number of PDFs in our corpus per year and
    decision. Gray numbers give the share of that year's total.
    \textsuperscript{$\dagger$}ICLR 2027 decisions had not been released at the time of writing; each of these papers will fall into either the accepted, rejected, or withdrawn category.}
  \label{tab:corpus-size}
  \centering
  \begin{tabular}{lrrrrr}
    \toprule
    Year & Accepted & Rejected & Withdrawn & Desk rejected & Total \\
    \midrule
    2017 & 196 \pct{40} & 290 \pct{60} & 0 \pct{0} & 0 \pct{0} & 486 \\
    2018 & 335 \pct{33} & 581 \pct{58} & 94 \pct{9} & 0 \pct{0} & 1{,}010 \\
    2019 & 502 \pct{32} & 915 \pct{58} & 150 \pct{10} & 0 \pct{0} & 1{,}567 \\
    2020 & 687 \pct{27} & 1{,}524 \pct{59} & 358 \pct{14} & 12 \pct{0} & 2{,}581 \\
    2021 & 858 \pct{29} & 1{,}726 \pct{58} & 391 \pct{13} & 16 \pct{1} & 2{,}991 \\
    2022 & 1{,}094 \pct{32} & 1{,}520 \pct{45} & 773 \pct{23} & 26 \pct{1} & 3{,}413 \\
    2023 & 1{,}571 \pct{32} & 2{,}220 \pct{45} & 1{,}131 \pct{23} & 17 \pct{0} & 4{,}939 \\
    2024 & 2{,}259 \pct{31} & 3{,}423 \pct{47} & 1{,}571 \pct{22} & 38 \pct{1} & 7{,}291 \\
    2025 & 3{,}703 \pct{32} & 4{,}902 \pct{42} & 2{,}933 \pct{25} & 69 \pct{1} & 11{,}607 \\
    2026 & 5{,}351 \pct{27} & 8{,}345 \pct{42} & 5{,}189 \pct{26} & 907 \pct{5} & 19{,}792 \\
    2027 & \multicolumn{2}{c}{40{,}864 \pct{95}\textsuperscript{$\dagger$}} & 297 \pct{1} & 1{,}819 \pct{4} & 42{,}980 \\
    \midrule
    \textbf{Total} & \multicolumn{2}{c}{\textbf{82{,}866} \pct{84}} & \textbf{12{,}887} \pct{13} & \textbf{2{,}904} \pct{3} & \textbf{98{,}657} \\
    \bottomrule
  \end{tabular}
\end{table}

\FloatBarrier
\section{Idea extraction}
\label{app:idea-extraction}

\subsection{Extraction setup}
\label{app:extraction}
\label{app:prompt}

We prompt Claude Haiku 5.5 with the system prompt below, which is identical for every paper; the user message contains only the main text of the paper. The system prompt ends with three few-shot examples, i.e., complete extractions for three well-known papers:
\begin{itemize}
  \setlength{\itemsep}{0pt}
  \item ``Do Deep Generative Models Know What They Don't Know?''~\citep{nalisnick2019deep}, an observation paper,
  \item ``On the difficulty of training Recurrent Neural Networks''~\citep{pascanu2013difficulty}, a method paper with observational hypotheses (a borderline case),
  \item ``Attention Is All You Need''~\citep{vaswani2017attention}, a method paper.
\end{itemize}
We choose widely known papers that the model can recall from memory, so that it can make sense of the template and map each field onto a familiar paper. Below, we list the system prompt, the user message, and the few-shot example for the Transformer paper.

\begin{promptbox}{System prompt}
You are an ML/AI research analyst. Read the attached paper and summarize it using the structure below.

General rules:

- Use only what the paper says. Never guess.
- Use exact names (e.g., "Llama-3-8B", "top-1 accuracy"), not generic terms (e.g., "standard metrics").
- Omit all formulas and variables; describe them in words instead.
- Empty fields: if a field does not apply to the paper, or the paper does not provide the information, write "N/A".
- Value types never change. String fields always contain a string. List fields always contain a list, so an empty list field is written as ["N/A"].
- Output valid JSON only: double quotes, no trailing commas, no comments, etc.

Early exit:

- If the paper type is Survey or Dataset or Benchmarking, do not fill in the other fields. Output one of the following:
{"Paper Type": "Survey"}
{"Paper Type": "Dataset or Benchmarking"}

Rules per field:

1. Paper Type
    - Pick exactly one of the following categories, spelled exactly as written. If the paper mixes types, choose the dominant one.
        1. Method: proposes a technical contribution such as a new algorithm, model, loss, or training procedure. Papers of this type typically involve tools. E.g., "Attention Is All You Need".
        2. Observation: the main contribution is an empirical or theoretical finding about existing models or data. Papers of this type typically involve hypotheses. E.g., "Scaling Laws for Neural Language Models".
        3. Dataset or Benchmarking: the main contribution is a new dataset or a unified comparison of existing methods. E.g., ImageNet.
        4. Survey: organizes existing literature. E.g., "A Survey of Large Language Models".
2. Problem Setting
    - Task: Describe the setting or task the paper addresses in one brief sentence. E.g., "Time series interpolation and forecasting".
    - Challenges: List up to five challenges of the task, each as a brief phrase. E.g., "noisy observations". Use ["N/A"] if the paper names no challenges.
    - Relevance: Explain in one sentence why the problem setting is relevant. E.g., "abundance in the real world".
3. Method
    - Tools: Which known or new technical tools does the paper apply to solve the problem? List all technical components that make up the paper's contribution. For each component, give its name and a standalone one-sentence definition. Define each tool in general terms, as it would appear in a glossary. Do not include the paper's findings, its specific settings or why the paper uses the tool. Don't use abbreviations in the name. This field is mainly intended for Method papers. If there are no tools, output [{"name": "N/A", "definition": "N/A"}].
    - Hypotheses: If the paper explicitly states and test hypotheses, list them here. Only include hypotheses or research questions that are explicitly stated. E.g., "RQ1: Is social learning more efficient than solo learning?" If none are explicitly stated, output ["N/A"]. This field is mainly intended for Observation papers.
4. Evaluation
    - Metrics: List all metrics used to assess the experiments as well as statistical tools to assess their robustness. Don't add descriptions or details. E.g., "negative log-likelihood", "standard deviation", "two-sided t-test", "clopper pearson confidence interval".
    - Datasets: List all datasets used, without descriptions or details. E.g., "CIFAR-10".
    - Baselines: List all compared methods, using model names rather than author names where possible. No descriptions or details. E.g., "LSTM".
    - Underlying Models: List the backbone models the method is implemented on, without descriptions or details. E.g., "Qwen-2.5-7B".
5. Research Idea: Summarize the paper's research idea in one sentence.

Output format (for Method and Observation papers):

{
  "Paper Type": "Method | Observation",
  "Problem Setting": {
    "Task": "<string>",
    "Challenges": ["<string>", "..."],
    "Relevance": "<string>"
  },
  "Method": {
    "Tools": [
      {
        "name": "<string>",
        "definition": "<string>"
      },
      {
        "name": "<string>",
        "definition": "<string>"
      }
    ],
    "Hypotheses": ["<string>", "..."]
  },
  "Evaluation": {
    "Metrics": ["<string>", "..."],
    "Datasets": ["<string>", "..."],
    "Baselines": ["<string>", "..."],
    "Underlying Models": ["<string>", "..."]
  },
  "Research Idea": "<string>"
}
\end{promptbox}

\begin{promptbox}{User message}
TEXT:
<main text of the paper>

OUTPUT:
\end{promptbox}

\begin{promptbox}{Few-shot example: ``Attention Is All You Need'' \citep{vaswani2017attention}}
{
  (*\jk{Paper Type}*): "Method",
  (*\jk{Problem Setting}*): {
    (*\jk{Task}*): "Sequence transduction, evaluated on machine translation and English constituency parsing.",
    (*\jk{Challenges}*): [
      "inherently sequential computation of recurrent models precludes parallelization within training examples",
      "memory constraints limit batching across examples at longer sequence lengths",
      "learning long-range dependencies between distant positions",
      "parsing output is subject to strong structural constraints and is significantly longer than the input",
      "RNN sequence-to-sequence models fail to attain state-of-the-art results in small-data regimes"
    ],
    (*\jk{Relevance}*): "Sequence modeling and transduction problems such as language modeling and machine translation are dominated by recurrent or convolutional encoder-decoder models whose sequential computation makes training slow and costly."
  },
  (*\jk{Method}*): {
    (*\jk{Tools}*): [
      {(*\jk{name}*): "Transformer", (*\jk{definition}*): "An encoder-decoder sequence transduction architecture built from stacked self-attention and point-wise fully connected layers, using no recurrence and no convolution."},
      {(*\jk{name}*): "Scaled Dot-Product Attention", (*\jk{definition}*): "An attention function that weights values by a softmax over the dot products of a query with all keys, with the dot products scaled down by the square root of the key dimension to avoid extremely small gradients."},
      {(*\jk{name}*): "Multi-Head Attention", (*\jk{definition}*): "A mechanism that linearly projects queries, keys and values several times with different learned projections, applies attention to each projection in parallel, and concatenates and projects the results so the model can jointly attend to different representation subspaces at different positions."},
      {(*\jk{name}*): "Self-Attention", (*\jk{definition}*): "An attention mechanism relating different positions of a single sequence to compute a representation of that sequence."},
      {(*\jk{name}*): "Encoder-Decoder Attention", (*\jk{definition}*): "An attention sub-layer in which queries come from the previous decoder layer and keys and values come from the encoder output, letting every decoder position attend over all input positions."},
      {(*\jk{name}*): "Masked Decoder Self-Attention", (*\jk{definition}*): "A decoder self-attention sub-layer that masks out connections to subsequent positions so that each prediction depends only on known outputs at earlier positions, preserving the auto-regressive property."},
      {(*\jk{name}*): "Position-wise Feed-Forward Network", (*\jk{definition}*): "A fully connected network of two linear transformations with a ReLU activation in between, applied to each position separately and identically."},
      {(*\jk{name}*): "Sinusoidal Positional Encoding", (*\jk{definition}*): "Fixed sine and cosine functions of different frequencies added to the input embeddings to inject information about token position."},
      {(*\jk{name}*): "Residual Connections with Layer Normalization", (*\jk{definition}*): "A residual connection around each sub-layer followed by layer normalization of the summed sub-layer input and output."},
      {(*\jk{name}*): "Shared Embedding and Pre-Softmax Weights", (*\jk{definition}*): "A single weight matrix shared between the input embedding layer, the output embedding layer and the pre-softmax linear transformation."},
      {(*\jk{name}*): "Adam Optimizer with Warmup Learning Rate Schedule", (*\jk{definition}*): "The Adam optimizer with a learning rate that increases linearly for a fixed number of warmup steps and then decreases proportionally to the inverse square root of the step number."},
      {(*\jk{name}*): "Residual Dropout", (*\jk{definition}*): "Dropout applied to the output of each sub-layer before it is added to the sub-layer input and normalized, and to the sums of embeddings and positional encodings."},
      {(*\jk{name}*): "Label Smoothing", (*\jk{definition}*): "A regularization technique that makes the model less certain about training targets."},
      {(*\jk{name}*): "Byte-Pair Encoding and Word-Piece Vocabulary", (*\jk{definition}*): "Subword tokenization schemes that encode sentences as sequences of tokens from a fixed vocabulary."},
      {(*\jk{name}*): "Checkpoint Averaging", (*\jk{definition}*): "Obtaining a single final model by averaging the parameters of the last several saved checkpoints."},
      {(*\jk{name}*): "Beam Search with Length Penalty", (*\jk{definition}*): "A decoding procedure that keeps a fixed number of candidate output sequences at each step and applies a penalty based on output length."}
    ],
    (*\jk{Hypotheses}*): ["N/A"]
  },
  (*\jk{Evaluation}*): {
    (*\jk{Metrics}*): ["BLEU", "perplexity", "F1", "training cost in floating point operations", "number of parameters"],
    (*\jk{Datasets}*): ["WMT 2014 English-German", "WMT 2014 English-French", "newstest2013", "newstest2014", "Wall Street Journal portion of the Penn Treebank", "high-confidence corpus", "BerkleyParser corpus"],
    (*\jk{Baselines}*): ["ByteNet", "Deep-Att + PosUnk", "GNMT + RL", "ConvS2S", "MoE", "Deep-Att + PosUnk Ensemble", "GNMT + RL Ensemble", "ConvS2S Ensemble", "Vinyals & Kaiser et al. (2014)", "BerkeleyParser (Petrov et al. (2006))", "Zhu et al. (2013)", "Recurrent Neural Network Grammar (Dyer et al. (2016))", "Huang & Harper (2009)", "McClosky et al. (2006)", "Luong et al. (2015)"],
    (*\jk{Underlying Models}*): ["Transformer (base model)", "Transformer (big)", "Transformer (4 layers)"]
  },
  (*\jk{Research Idea}*): "Replace recurrence and convolution in encoder-decoder sequence transduction models entirely with attention mechanisms, yielding the Transformer, which is more parallelizable, trains significantly faster, and achieves state-of-the-art translation quality."
}
\end{promptbox}

\FloatBarrier
\subsection{Paper type classification}
\begin{figure}[t]
  \centering
  \includegraphics[width=\textwidth]{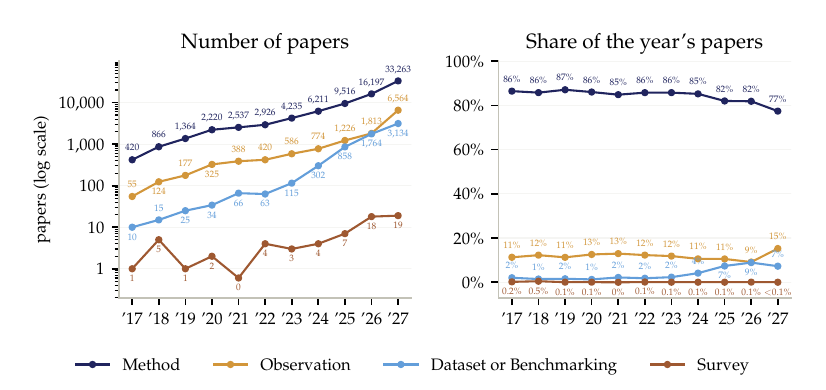}
  \caption{Paper types in our corpus per year: number of papers (left) and share of the year's papers (right).}
  \label{fig:paper-types}
\end{figure}

\Cref{fig:paper-types} shows the paper-type labels we obtain from the ``paper type'' JSON field of the extraction. As expected, most ICLR submissions propose a new method (81\%), smaller shares report observations (13\%) or introduce benchmarks (6\%), and a negligible share are surveys (<1\%).

\subsection{Idea extraction results}
\label{app:extraction-results}

\begin{figure}[!htb]
  \centering
  \includegraphics[width=0.85\textwidth]{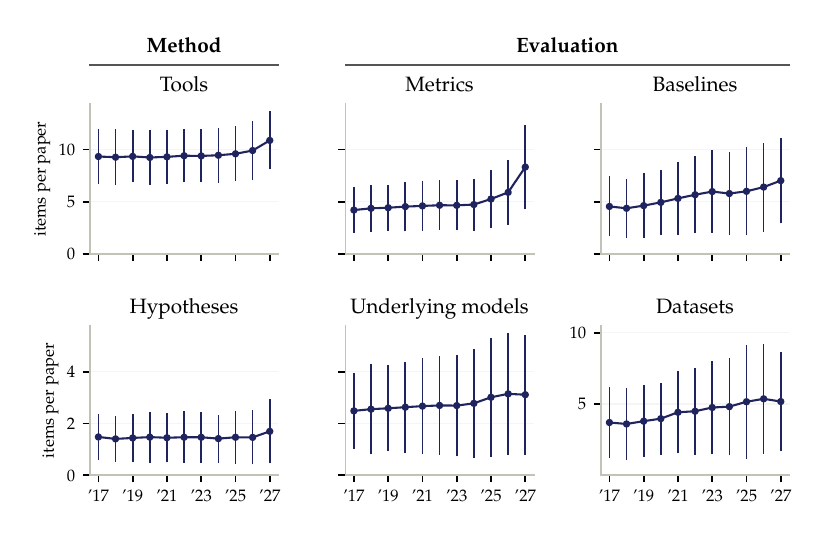}
  \caption{Number of items listed per method and observation paper for each field of the extraction template, per year. Dots denote the mean, vertical lines $\pm$ one standard deviation.}
  \label{fig:fields-per-paper}
\end{figure}

\Cref{fig:fields-per-paper} shows how many tools, hypotheses, metrics, datasets, baselines, and underlying models are listed per method and observation paper in each year. Interestingly, the numbers of tools, metrics, and hypotheses are stable until 2026, and their means increase slightly in 2027. The numbers of baselines, datasets, and underlying models show a gradual upward trend over the past 11 submission cycles.

Below we list two examples of our extraction for two well-known ICLR papers: LoRA~\citep{hu2022lora} and Flow Matching~\citep{lipman2023flow}.

\FloatBarrier
\begin{outputbox}{Extraction: ``LoRA: Low-Rank Adaptation of Large Language Models'' \citep{hu2022lora}}
{
  (*\jk{Paper Type}*): "Method",
  (*\jk{Problem Setting}*): {
    (*\jk{Task}*): "Parameter-efficient adaptation of large pre-trained Transformer language models to downstream natural language understanding and generation tasks.",
    (*\jk{Challenges}*): [
      "full fine-tuning produces a complete new copy of all parameters for each task, which is prohibitively expensive for GPT-3 175B",
      "adapter layers add sequential computation that increases inference latency, especially when the batch size is one",
      "prefix-style prompt optimization is hard to optimize and reduces the sequence length available for the downstream task",
      "existing efficient adaptation methods often fail to match the quality of fine-tuning baselines",
      "training with adaptive optimizers requires gradient and optimizer state memory for all parameters"
    ],
    (*\jk{Relevance}*): "Adapting one large pre-trained language model to many downstream applications is common, and storing and deploying independent fine-tuned instances of very large models is a critical deployment challenge."
  },
  (*\jk{Method}*): {
    (*\jk{Tools}*): [
      {(*\jk{name}*): "Low-Rank Adaptation", (*\jk{definition}*): "A parameter-efficient adaptation method that freezes the pre-trained weights and trains only low-rank matrices whose product is added in parallel to each targeted dense layer."},
      {(*\jk{name}*): "Low-rank decomposition of weight updates", (*\jk{definition}*): "Representing the update to a weight matrix as the product of two much smaller matrices whose shared dimension, the rank, is far below the dimensions of the original matrix."},
      {(*\jk{name}*): "Random Gaussian and zero initialization of low-rank factors", (*\jk{definition}*): "Initializing one low-rank factor with random Gaussian values and the other with zeros so that the weight update is zero at the start of training."},
      {(*\jk{name}*): "Scaling of the low-rank update", (*\jk{definition}*): "Multiplying the low-rank update by a constant divided by the rank, so that changing the rank requires less retuning of hyperparameters."},
      {(*\jk{name}*): "Merging of low-rank updates into pre-trained weights", (*\jk{definition}*): "Precomputing the sum of the frozen weight matrix and the low-rank product so that inference uses a single standard weight matrix and adds no extra latency."},
      {(*\jk{name}*): "Attention-only adaptation", (*\jk{definition}*): "Restricting the low-rank updates to the query and value projection matrices of the self-attention modules while freezing the feed-forward (MLP) modules."}
    ],
    (*\jk{Hypotheses}*): ["The change in weights during model adaptation has a low intrinsic rank."]
  },
  (*\jk{Evaluation}*): {
    (*\jk{Metrics}*): ["number of trainable parameters", "GPU memory requirement", "VRAM consumption during training", "checkpoint size", "training throughput", "inference latency", "model quality", "standard deviation over random seeds"],
    (*\jk{Datasets}*): ["GLUE", "MRPC", "RTE", "STS-B", "MNLI", "WikiSQL", "SAMSum", "E2E NLG Challenge", "WebNLG", "DART"],
    (*\jk{Baselines}*): ["Fine-Tuning (FT)", "FTTop2", "BitFit", "Prefix-embedding tuning (PreEmbed)", "Prefix-layer tuning (Pre-Layer)", "AdapterH", "AdapterL", "AdapterP", "AdapterD"],
    (*\jk{Underlying Models}*): ["RoBERTa base", "RoBERTa large", "DeBERTa XXL", "GPT-2 medium", "GPT-2 large", "GPT-3 175B"]
  },
  (*\jk{Research Idea}*): "Freeze the pre-trained weights of a Transformer and train low-rank decomposition matrices injected into its dense layers, based on the hypothesis that weight updates during adaptation have low intrinsic rank, so that adaptation needs far fewer trainable parameters and, once merged, adds no inference latency."
}
\end{outputbox}

\begin{outputbox}{Extraction: ``Flow Matching for Generative Modeling'' \citep{lipman2023flow}}
{
  (*\jk{Paper Type}*): "Method",
  (*\jk{Problem Setting}*): {
    (*\jk{Task}*): "Simulation-free training of Continuous Normalizing Flows for generative modeling by regressing neural vector fields onto target vector fields that generate chosen probability paths between noise and data.",
    (*\jk{Challenges}*): [
      "maximum likelihood training of Continuous Normalizing Flows requires expensive numerical ODE simulations",
      "existing simulation-free methods involve intractable integrals or biased gradients",
      "the marginal probability path and marginal vector field are intractable to compute",
      "restriction to simple diffusion processes confines the space of sampling probability paths, leading to very long training times",
      "diffusion sampling trajectories can overshoot the final sample, causing unnecessary backtracking"
    ],
    (*\jk{Relevance}*): "Diffusion-based models have driven recent advances in image generation, but they are restricted to a narrow family of probability paths, while Continuous Normalizing Flows can model arbitrary probability paths and scalable training for them would open the door beyond diffusion."
  },
  (*\jk{Method}*): {
    (*\jk{Tools}*): [
      {(*\jk{name}*): "Flow Matching objective", (*\jk{definition}*): "A training objective that regresses a neural time-dependent vector field onto a target vector field that generates a desired probability path between a simple prior and a data distribution."},
      {(*\jk{name}*): "Continuous Normalizing Flow", (*\jk{definition}*): "A deep parametric model in which a neural network defines a time-dependent vector field whose ordinary differential equation flow transforms a simple prior density into a more complicated density."},
      {(*\jk{name}*): "Conditional Flow Matching objective", (*\jk{definition}*): "A per-example regression objective that uses conditional probability paths and conditional vector fields, and that yields the same gradients with respect to the model parameters as the original Flow Matching objective."},
      {(*\jk{name}*): "Marginalization of conditional probability paths and vector fields", (*\jk{definition}*): "The aggregation of per-example conditional probability paths and conditional vector fields over the data distribution, producing a marginal probability path and a marginal vector field that generates it."},
      {(*\jk{name}*): "Gaussian conditional probability path", (*\jk{definition}*): "A conditional probability path in which each conditional distribution is a Gaussian with a time-dependent mean and a time-dependent standard deviation, starting from a standard Gaussian at time zero."},
      {(*\jk{name}*): "Affine flow map and its closed-form vector field", (*\jk{definition}*): "A time-dependent affine transformation that pushes a standard Gaussian to a Gaussian with prescribed mean and standard deviation, together with the unique vector field that generates it, which is computed in closed form."},
      {(*\jk{name}*): "Optimal Transport conditional path", (*\jk{definition}*): "A Gaussian conditional probability path whose mean and standard deviation change linearly in time, whose flow is the Wasserstein-2 optimal transport displacement map and whose particles move along straight lines at constant speed."},
      {(*\jk{name}*): "Diffusion conditional vector fields", (*\jk{definition}*): "Conditional vector fields derived from Gaussian conditional paths of diffusion processes, including the Variance Exploding path and the Variance Preserving path, which are used as special instances of the general Gaussian family."},
      {(*\jk{name}*): "Push-forward operator", (*\jk{definition}*): "An operator that transforms a probability density under an invertible map by evaluating the density at the inverse image and multiplying by the determinant of the inverse map's Jacobian."}
    ],
    (*\jk{Hypotheses}*): ["N/A"]
  },
  (*\jk{Evaluation}*): {
    (*\jk{Metrics}*): ["negative log-likelihood (NLL)", "bits per dimension (BPD)", "Frechet Inception Distance (FID)", "number of function evaluations (NFE)", "per-pixel MSE", "Inception Score (IS)", "PSNR", "SSIM"],
    (*\jk{Datasets}*): ["CIFAR-10", "ImageNet 32", "ImageNet 64", "ImageNet 128", "2D checkerboard", "ImageNet validation set"],
    (*\jk{Baselines}*): ["DDPM", "Score Matching (SM)", "Score Flow (SF)", "VDM", "Dhariwal & Nichol (2021)", "IC-GAN", "Regression", "SR3"],
    (*\jk{Underlying Models}*): ["U-Net"]
  },
  (*\jk{Research Idea}*): "Train Continuous Normalizing Flows in a simulation-free way by regressing onto conditional vector fields of chosen Gaussian probability paths, particularly the Optimal Transport path with straight-line trajectories, so that training and sampling become faster and more robust than diffusion-based methods."
}
\end{outputbox}

\FloatBarrier
\section{Tool clustering}\label{app:tool-clustering}

Haiku~5.5 extracts a total of 935{,}765 tools from the 92{,}224 method and observation papers, each given as a name and a one-sentence definition. Since the same tool is often referenced differently across papers (e.g., \emph{LoRA}, \emph{Low-Rank Adaptation}, \emph{LoRA module}), we group the tools into clusters, each representing one tool. We proceed in two steps: we first merge tools with the same name, and then merge tools with different names based on the similarity of their names and definitions.

\begin{figure}[t]
  \centering
  \includegraphics[width=\textwidth]{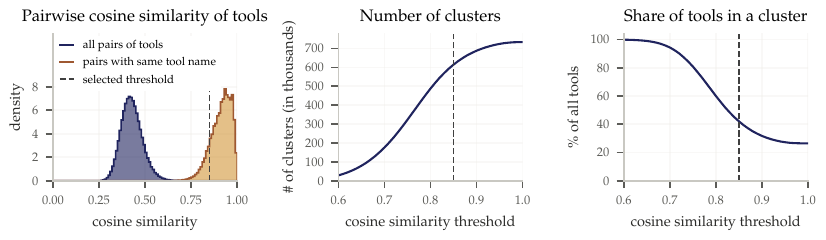}
  \caption{Tool clustering as a function of the similarity threshold. \textbf{Left:} Cosine similarity between all pairs of tools and between pairs of tools with the same (normalized) name. \textbf{Middle:} Number of clusters. \textbf{Right:} Share of tools that share their cluster with at least one other tool. The dashed line marks the selected threshold of 0.85.}
  \label{fig:tool-threshold-overview}
\end{figure}

\paragraph{Embedding} To measure how similar two tools are, we embed every tool as the text ``\texttt{name: definition}'' with Qwen3-Embedding-4B~\citep{zhang2025qwen3embedding} and compute the cosine similarity of the embeddings. Qwen3-Embedding takes an instruction that tells the model which kind of similarity matters. We use ``Given the name and definition of a method, technique, model or tool used in a machine learning paper, retrieve other names and definitions that describe the identical concept.'' Without such an instruction, tools that are merely related (e.g., GRU and LSTM) lie close together because they share a topic. Asking for texts that describe the \emph{identical} concept steers the embedding towards separating the same tool from related but different tools, which is exactly the distinction we need. 

\paragraph{Step 1: Merging tools with the same name} We normalize each name (Unicode normalization, lower case, and removing text in parentheses or brackets, leading articles, and all non-alphanumeric characters; e.g., ``Low-Rank Adaptation (LoRA)'' $\rightarrow$ \texttt{lowrankadaptation}). We merge all tools with the same normalized name if their mean pairwise cosine similarity is at least 0.7, set by manual inspection. Step~1 merges 43{,}493 names and leaves 733{,}913 \emph{units} (merged names and single tools). Tools with the same name are now merged, but the same tool can still appear under different names (e.g., \emph{LoRA} and \emph{Low-Rank Adaptation}). To merge these, we turn to the similarity of names and definitions.

\paragraph{Step 2: Clustering by average cosine similarity} Step~1 only merges tools that share a name, but the same tool is often referred to by different names. To merge these, we cluster on the cosine similarity of their definitions, which needs its own threshold $t$. To choose it, we first look at the distribution of cosine similarities (\Cref{fig:tool-threshold-overview}, left). A random pair of tools has a cosine similarity of about 0.42, and only 0.05\% of all pairs exceed 0.7. Pairs that share a name, which likely refer to the same tool, score much higher: 99.8\% of them exceed 0.7 and 95\% exceed 0.8. The threshold that separates the same tool from different tools is therefore likely above 0.7, so we test $t \in \{0.7, 0.75, 0.8, 0.85, 0.9, 0.95\}$. For each threshold, we repeatedly merge the two most similar clusters until no two clusters reach $t$, where a merged cluster enters as the mean embedding of its tools. We measure the similarity of two clusters as the average cosine similarity over all pairs of their units (average linkage) rather than the similarity of their single most similar pair (single linkage), because single linkage chains unrelated tools together: at $t=0.85$, its largest cluster contains 34\% of all tools, compared with 0.4\% under average linkage.

\paragraph{Threshold selection} We evaluate each threshold against gold labels. To get these labels, we show two LLMs, Claude Haiku~5.5 and GPT-6 Luna, the names and definitions of two tools and ask whether they refer to the same tool (prompt at the end of this section). We evaluate against each LLM's labels separately. Labeling every pair of tools is too costly, and two random tools almost never refer to the same tool, so we only label tools that lie close to each other in the embedding space. We sample 20 disjoint neighbourhoods from the clustering at the loosest threshold, 0.7. Each neighbourhood consists of a random seed cluster with at least two distinct tool texts and its five nearest clusters by centroid cosine similarity. The clusters are nested, so each neighbourhood also contains the complete clusters of all higher thresholds, and one set of labels serves all thresholds. We label every tool in these neighbourhoods (1{,}620 distinct tool texts, 91{,}122 pairs). This yields 1{,}100 gold groups with Haiku and 988 with Luna.

\begin{figure}[t]
  \centering
  \includegraphics[width=\textwidth]{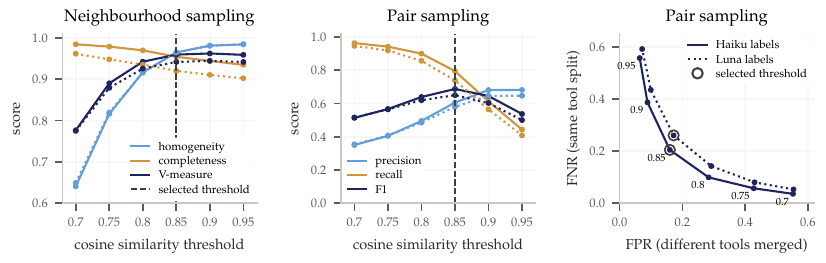}
  \caption{LLM evaluation of the cosine similarity threshold. We select a threshold of 0.85 (dashed line, circles), which best balances merging different tools against splitting the same tool. On 20 fully labeled neighbourhoods, homogeneity rises and completeness falls with the threshold, and the V-measure reaches its plateau at 0.85 (left). On 30K individual tool pairs, F1 also peaks at 0.85 (middle), and 0.85 lies at the elbow of the curve of false negative rate against false positive rate (right, one point per threshold). Solid lines show Haiku~5.5 labels, dotted lines Luna labels.}
  \label{fig:tool-threshold-eval}
\end{figure}

We measure cluster quality with standard clustering metrics, which separate the two possible errors: merging different tools into one cluster and splitting the same tool across clusters. Let $C$ denote the clusters, $G$ the gold groups, and $H$ the entropy. \emph{Homogeneity} $1 - H(G \mid C)/H(G)$ penalizes merging: it is 1 if every cluster contains only one tool. \emph{Completeness} $1 - H(C \mid G)/H(C)$ penalizes splitting: it is 1 if every tool lies in a single cluster. The \emph{V-measure} is their harmonic mean, so it is high only if a clustering avoids both errors~\citep{rosenberg2007vmeasure}. \Cref{fig:tool-threshold-eval} (left) shows that homogeneity rises and completeness falls as the threshold increases. At $t=0.85$, the V-measure reaches its plateau (Haiku 0.960, Luna 0.942). This is also where homogeneity and completeness cross, so $t=0.85$ balances merging different tools against splitting the same tool, which is why we select the threshold.

The 20 neighbourhoods cover only a small part of the tools, so we confirm the threshold on a much wider sample. Labeling complete neighbourhoods at this scale would be too costly, so we label 30{,}000 individual tool pairs instead. Half of them come from the same cluster and half from different clusters, drawn at every threshold. Since single pairs do not give a complete grouping required for the metrics above, we evaluate with precision, recall, and F1, treating a pair as correct if the clustering agrees with the LLM on whether both tools are the same. Here too, F1 peaks at $t=0.85$ for both LLMs (Haiku 0.69, Luna 0.65; \Cref{fig:tool-threshold-eval}, middle). Lower thresholds merge more different tools, and higher thresholds split more of the same tool (\Cref{fig:tool-threshold-eval}, right). This second approach also confirms a threshold at $t=0.85$.

\paragraph{Resulting clusters} At $t=0.85$, the 935{,}765 tools form 614{,}442 clusters, and 42\% of all tools share their cluster with at least one other tool (\Cref{fig:tool-threshold-overview}, middle and right). The prompt for the same-tool judgment is shown below.

\FloatBarrier
\begin{promptbox}{System prompt: same-tool judgment}
You compare two tools (methods, models, algorithms, datasets, benchmarks, metrics, software, techniques) that were extracted from different machine-learning research papers. Each tool is given as a name and a short definition written for that paper.

Decide whether both refer to the SAME concept.
- Same concept (true): the identical method/model/dataset/technique, even if spelled, abbreviated or worded differently (e.g. "LoRA" vs "Low-Rank Adaptation"), described at a different level of detail, or used with different hyperparameters, sizes or settings in the two papers.
- Different concepts (false): merely related or similar tools, a variant / extension / special case of the other, one is a component of the other, or two different instances of the same family (e.g. "GRU" vs "LSTM", "ResNet-50 backbone" vs "ResNet with attention", "CIFAR-10" vs "CIFAR-100").

Input format:
PAIR: {"A": {"name": ..., "definition": ...}, "B": {"name": ..., "definition": ...}}
ANSWER:

Complete the ANSWER directly with exactly one word, true or false. No explanation.
\end{promptbox}

\FloatBarrier
\section{Excess tools}\label{app:excess-tools}

\subsection{Frequency of top tools per year}\label{app:excess-years}

\begin{figure}[!b]
  \centering
  \includegraphics[width=0.86\textwidth]{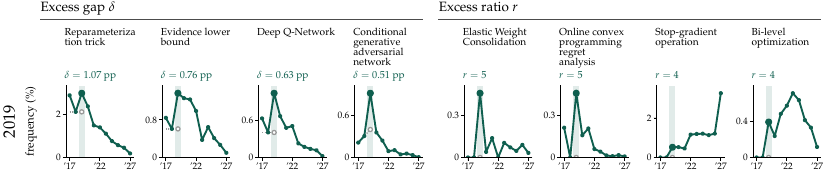}
  \vspace{2pt}
  \includegraphics[width=0.86\textwidth]{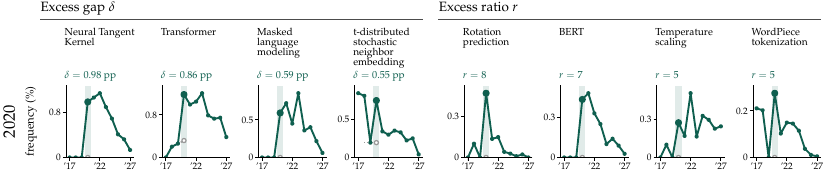}
  \vspace{2pt}
  \includegraphics[width=0.86\textwidth]{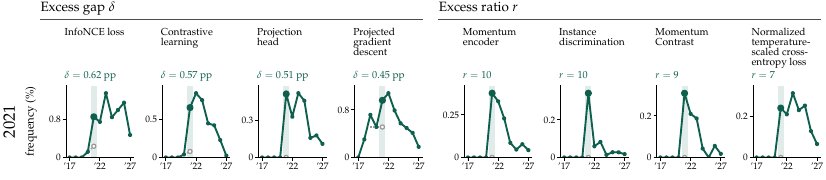}
  \vspace{2pt}
  \includegraphics[width=0.86\textwidth]{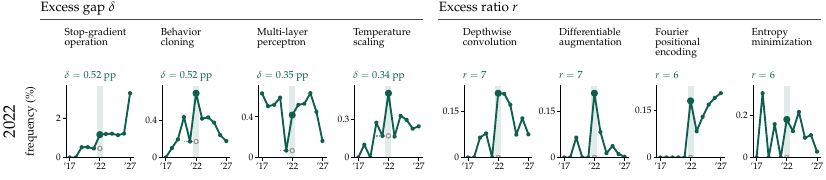}
  \vspace{2pt}
  \includegraphics[width=0.86\textwidth]{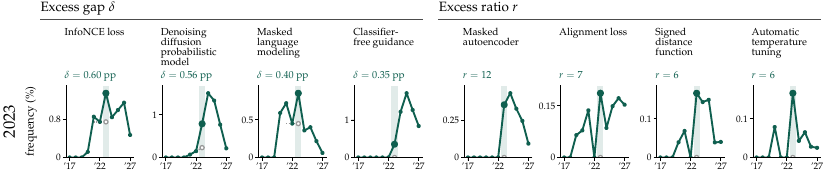}
  \caption{Tools in ICLR 2019--2023 with the highest excess gap $\delta$ (left) and excess ratio $r$ (right). Each panel shows the share of papers using the tool from 2017 to 2027 (green line) and the share expected from a linear extrapolation of the two previous years (gray dashed line, open circle).}
  \label{fig:excess-years-a}
\end{figure}

\begin{figure}[p]
  \centering
  \includegraphics[width=\textwidth]{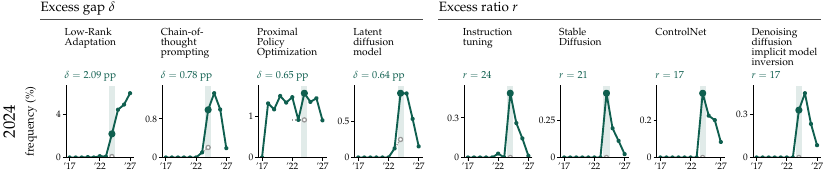}
  \vspace{4pt}
  \includegraphics[width=\textwidth]{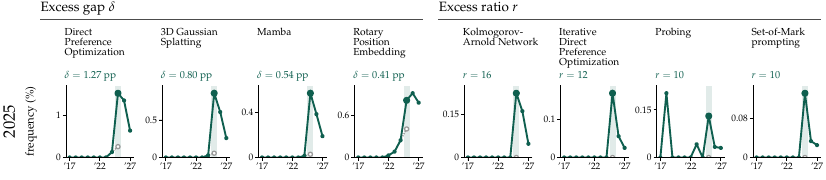}
  \vspace{4pt}
  \includegraphics[width=\textwidth]{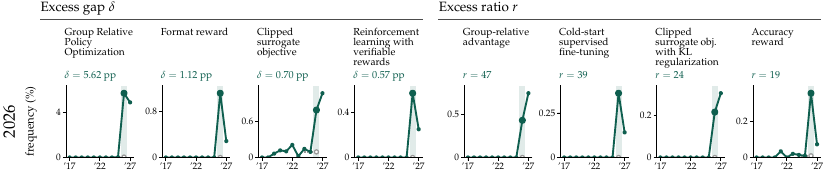}
  \vspace{4pt}
  \includegraphics[width=\textwidth]{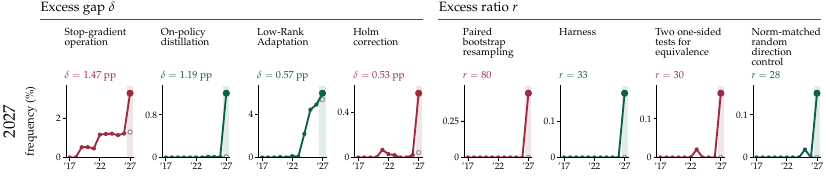}
  \caption{Tools in ICLR 2024--2027 with the highest excess gap $\delta$ (left) and excess ratio $r$ (right). In earlier years, the top tools reflect research trends. In 2027, statistical tools also show an excess, in addition to the research trends.}
  \label{fig:excess-years-b}
\end{figure}

\Cref{fig:excess-years-a,fig:excess-years-b} show the four tools with the highest excess ratio and excess gap, respectively, for every ICLR year from 2019 to 2027. We start at 2019 because it is the first year with two preceding years to extrapolate from.

\FloatBarrier
\subsection{Thresholding excess tools}\label{app:excess-selection}

\begin{figure}[!t]
  \centering
  \includegraphics[width=0.8\textwidth]{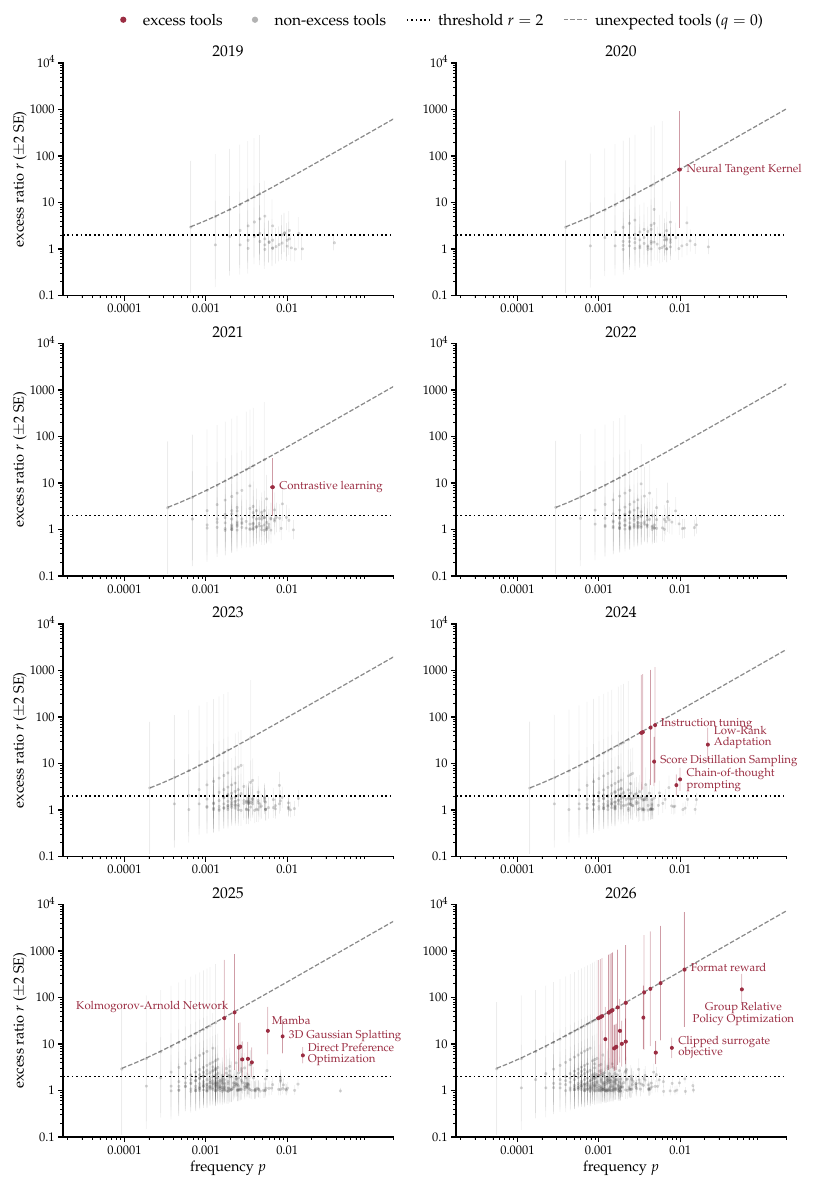}
  \caption{Excess ratio $r$ with $\pm 2$ standard errors against the frequency $p$ in ICLR 2019--2026.}
  \label{fig:excess-selection-ratio}
\end{figure}

\begin{figure}[p]
  \centering
  \includegraphics[width=0.82\textwidth]{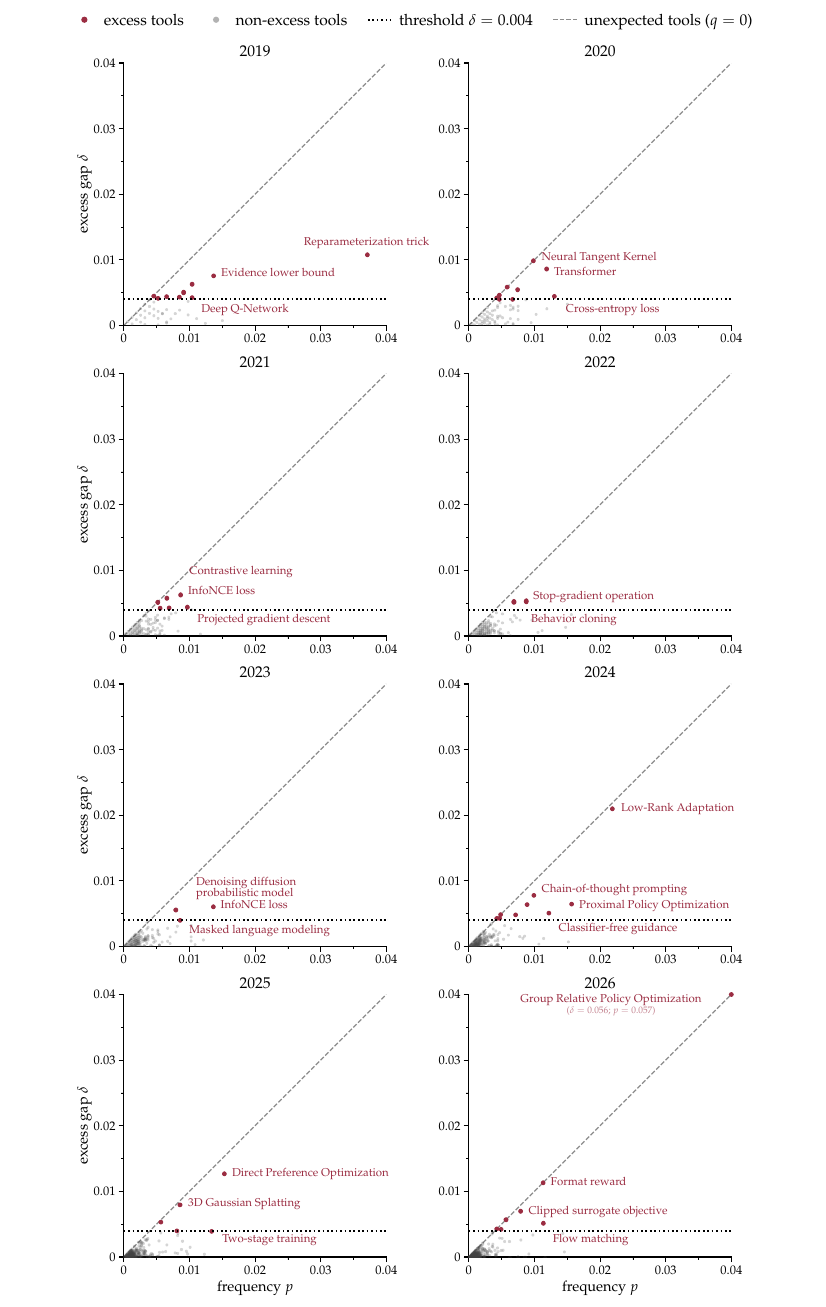}
  \caption{Excess gap $\delta$ against the frequency $p$ in ICLR 2019--2026.}
  \label{fig:excess-selection-gap}
\end{figure}

We call a tool an \emph{excess tool} if its excess gap exceeds 0.4 percentage points ($\delta > 0.004$) or if the lower bound of the two-standard-error interval of its excess ratio exceeds $r = 2$. As an approximation, we write the ratio as $r_t(m) = a/c$ and compute the standard error of $\ln r_t(m)$ as $\mathrm{SE} = \sqrt{1/a + 1/c - 2/N_t}$, where $a = p_t(m)\,N_t$ is the number of papers using the tool and $c = q_t(m)\,N_t$ is its extrapolated count. If $a$ or $c$ is zero, we add a smoothing constant of $0.5$ to both. \Cref{fig:excess-selection-ratio,fig:excess-selection-gap} show the selection for every year from 2019 to 2026, as \Cref{fig:excess-selection} does for 2027.

\FloatBarrier
\subsection{List of all excess tools}\label{app:excess-list}

{\fontsize{6.25}{7.2}\selectfont\setlength{\tabcolsep}{1.5pt}\renewcommand{\arraystretch}{0.85}
\setlength{\LTcapwidth}{\textwidth}
\begin{longtable}{@{}>{\raggedright\arraybackslash}p{0.16\textwidth}|p{0.675\textwidth}|r|r|r|r@{}}
\caption{Excess tools and their definitions in ICLR 2019--2027, selected by the criteria in \Cref{app:excess-selection}. The table lists the excess ratio $r$ (computed from add-one smoothed shares $(n_t+1)/(N_t+1)$), the excess gap $\delta$ (in percentage points), the observed share $p_t$ (in percent), and the number of papers using the tool $n_t$. Bold values exceed their selection threshold.}\label{tab:excess-tools-list}\\
\toprule
Tool & Definition & $r$ & \shortstack{$\delta$\\(pp)} & \shortstack{$p_t$\\(\%)} & $n_t$ \\
\midrule
\endfirsthead
\toprule
Tool & Definition & $r$ & \shortstack{$\delta$\\(pp)} & \shortstack{$p_t$\\(\%)} & $n_t$ \\
\midrule
\endhead
\bottomrule
\endfoot
\bottomrule
\endlastfoot
\rowcolor{gray!15}\multicolumn{6}{c}{\textit{ICLR 2019 (12 tools, $N = 1{,}541$ papers)}} \\
\midrule
Reparameterization trick & A technique that writes a sample from a Gaussian as a deterministic function of its mean, its standard deviation, and an independent standard normal noise variable, so that gradients can flow through the sampling step. & 1.4 & \textbf{1.07} & 3.70 & 57 \\\addlinespace[1.5pt]
Evidence lower bound & A lower bound on the marginal log-likelihood of the data, composed of an expected reconstruction term and a regularization term measuring the divergence between the approximate posterior and the prior. & 2.0 & \textbf{0.76} & 1.36 & 21 \\\addlinespace[1.5pt]
Deep Q-Network & A Q-learning agent that approximates the action-value function with a neural network trained on experiences drawn from a replay buffer. & 2.2 & \textbf{0.63} & 1.04 & 16 \\\addlinespace[1.5pt]
Conditional generative adversarial network & A generative adversarial network in which the generator is conditioned on an input, here a neutral face image and landmark points, to produce an output image matching the conditioning. & 2.4 & \textbf{0.51} & 0.91 & 14 \\\addlinespace[1.5pt]
Multi-head attention & A mechanism that computes several independently parameterized attention outputs and concatenates them to enhance model performance. & 2.5 & \textbf{0.50} & 0.91 & 14 \\\addlinespace[1.5pt]
Elastic Weight Consolidation & A regularization method that penalizes changes to each parameter in proportion to its Fisher information, pulling the parameters toward values learned for the previous task. & 5.1 & \textbf{0.45} & 0.45 & 7 \\\addlinespace[1.5pt]
Online convex programming regret analysis & A framework that views optimization as a repeated game between an algorithm and an adversary and measures performance by the gap between the algorithm's total loss and the total loss of the best fixed decision in hindsight. & 5.1 & \textbf{0.45} & 0.45 & 7 \\\addlinespace[1.5pt]
Scaled dot-product attention & An attention function that weights values by a softmax over the scaled dot products between queries and keys. & 2.4 & \textbf{0.45} & 0.65 & 10 \\\addlinespace[1.5pt]
Episodic training & A training procedure that repeatedly samples a random subset of classes and splits examples within each class into a support set and query points, so that each training episode mimics the test-time task. & 2.4 & \textbf{0.45} & 0.65 & 10 \\\addlinespace[1.5pt]
Spectral normalization & A weight normalization technique that divides each layer's weight matrix by its spectral norm so that the layer's Lipschitz norm is at most one, thereby controlling the Lipschitz constant of the discriminator. & 2.3 & \textbf{0.44} & 0.84 & 13 \\\addlinespace[1.5pt]
Kullback-Leibler divergence & A measure of how one probability distribution differs from another, used here to compare the distribution of the next latent state with the distribution predicted by the dynamic model. & 1.6 & \textbf{0.43} & 1.04 & 16 \\\addlinespace[1.5pt]
Knowledge distillation & A transfer technique in which a student network is trained to match the softened output label distribution of a teacher network. & 2.9 & \textbf{0.42} & 0.52 & 8 \\\addlinespace[1.5pt]
\midrule
\rowcolor{gray!15}\multicolumn{6}{c}{\textit{ICLR 2020 (11 tools, $N = 2{,}545$ papers)}} \\
\midrule
Transformer & An attention-based sequence model built from multiple attention layers, used here as the autoregressive model that is prefixed with the latent code. & 3.5 & \textbf{0.86} & 1.18 & 30 \\\addlinespace[1.5pt]
Masked language modeling & A training objective that masks a subset of input tokens and trains the model to predict the masked tokens from their context. & 9.7 & \textbf{0.59} & 0.59 & 15 \\\addlinespace[1.5pt]
t-distributed stochastic neighbor embedding & A dimensionality reduction technique that maps high-dimensional vectors into two dimensions while preserving local neighborhood structure, used here to visualize hidden states. & 3.0 & \textbf{0.55} & 0.75 & 19 \\\addlinespace[1.5pt]
Rotation prediction & A self-supervised task that rotates an input image by 0, 90, 180 or 270 degrees and trains the model to classify the rotation angle as a four-way classification problem. & 7.9 & \textbf{0.47} & 0.47 & 12 \\\addlinespace[1.5pt]
Cross-entropy loss & A loss function that measures the divergence between predicted class probabilities and the true class labels. & 1.5 & \textbf{0.45} & 1.30 & 33 \\\addlinespace[1.5pt]
Bidirectional Encoder Representations from Transformers & A pretrained bidirectional Transformer encoder that produces contextual token representations and is fine-tuned for downstream tasks. & 7.3 & \textbf{0.43} & 0.43 & 11 \\\addlinespace[1.5pt]
Gaussian mixture model & A probabilistic model that represents data as a weighted sum of several Gaussian components, each with its own mean and covariance. & 2.2 & \textbf{0.41} & 0.67 & 17 \\\addlinespace[1.5pt]
Normalizing flow & A family of methods that applies a sequence of invertible mappings to a simple random variable to obtain a more complicated random variable with a tractable density. & 3.9 & \textbf{0.41} & 0.47 & 12 \\\addlinespace[1.5pt]
Epsilon-greedy exploration & An exploration strategy that selects the highest-probability action with probability one minus epsilon and a uniformly random action with probability epsilon. & 3.9 & \textbf{0.41} & 0.47 & 12 \\\addlinespace[1.5pt]
$\beta$-VAE & A variational autoencoder whose objective weights the divergence between the approximate posterior and a unit Gaussian prior by a single hyperparameter $\beta$, which limits latent channel capacity and encourages statistically independent latent factors. & 3.9 & \textbf{0.41} & 0.47 & 12 \\\addlinespace[1.5pt]
Neural Tangent Kernel & A kernel defined by the gradients of a network's outputs with respect to its parameters, which describes the training dynamics of sufficiently wide networks as a linear model. & \textbf{15.7} & \textbf{0.98} & 0.98 & 25 \\\addlinespace[1.5pt]
\midrule
\rowcolor{gray!15}\multicolumn{6}{c}{\textit{ICLR 2021 (6 tools, $N = 2{,}925$ papers)}} \\
\midrule
InfoNCE loss & A lower-bound estimator of mutual information based on noise contrastive estimation, which trains a model to identify one positive sample among a set of negative samples. & 3.6 & \textbf{0.62} & 0.85 & 25 \\\addlinespace[1.5pt]
Projection head & A small multilayer perceptron placed after the encoder that maps the encoder output to a lower-dimensional space during pre-training and is removed before evaluation. & 13.9 & \textbf{0.51} & 0.51 & 15 \\\addlinespace[1.5pt]
Projected gradient descent & An iterative optimization method that takes gradient steps and then projects the result back onto the set of valid inputs, such as the valid pixel range for images. & 1.8 & \textbf{0.45} & 0.96 & 28 \\\addlinespace[1.5pt]
Langevin dynamics & A Markov chain Monte Carlo procedure that iteratively moves a sample along the gradient of its log-density plus Gaussian white noise, so that the chain samples from the target distribution. & 2.7 & \textbf{0.43} & 0.68 & 20 \\\addlinespace[1.5pt]
Contrastive loss & A loss function that pulls together the outputs for positive pairs and pushes apart the outputs for negative pairs until their distance exceeds a margin. & 3.7 & \textbf{0.43} & 0.55 & 16 \\\addlinespace[1.5pt]
Contrastive learning & A representation learning approach that divides an input into views and maximizes the mutual information between encoded views of the same input while using views from other inputs as negative samples. & \textbf{7.4} & \textbf{0.57} & 0.65 & 19 \\\addlinespace[1.5pt]
\midrule
\rowcolor{gray!15}\multicolumn{6}{c}{\textit{ICLR 2022 (2 tools, $N = 3{,}346$ papers)}} \\
\midrule
Stop-gradient operation & An operation that treats its input as a constant during gradient-based optimization so that no gradient flows back through it. & 2.4 & \textbf{0.52} & 0.87 & 29 \\\addlinespace[1.5pt]
Behavior cloning & A supervised learning procedure that trains a policy to reproduce the actions in a dataset by minimizing a squared error between predicted and recorded actions. & 3.5 & \textbf{0.52} & 0.69 & 23 \\\addlinespace[1.5pt]
\midrule
\rowcolor{gray!15}\multicolumn{6}{c}{\textit{ICLR 2023 (3 tools, $N = 4{,}821$ papers)}} \\
\midrule
InfoNCE loss & A lower-bound estimator of mutual information based on noise contrastive estimation, which trains a model to identify one positive sample among a set of negative samples. & 1.8 & \textbf{0.60} & 1.35 & 65 \\\addlinespace[1.5pt]
Denoising diffusion probabilistic model & A generative model that reverses a fixed forward chain of Gaussian noising steps by training a network to predict the added noise at each step. & 3.2 & \textbf{0.56} & 0.79 & 38 \\\addlinespace[1.5pt]
Masked language modeling & A training objective that masks a subset of input tokens and trains the model to predict the masked tokens from their context. & 1.8 & \textbf{0.40} & 0.85 & 41 \\\addlinespace[1.5pt]
\midrule
\rowcolor{gray!15}\multicolumn{6}{c}{\textit{ICLR 2024 (11 tools, $N = 6{,}985$ papers)}} \\
\midrule
Proximal Policy Optimization & A policy-gradient reinforcement learning algorithm that limits the size of each policy update using a clipped surrogate objective. & 1.7 & \textbf{0.65} & 1.56 & 109 \\\addlinespace[1.5pt]
Classifier-free guidance & A sampling technique for diffusion models that combines conditional and unconditional noise predictions, with a guidance weight that trades off text controllability against image fidelity. & 1.7 & \textbf{0.51} & 1.22 & 85 \\\addlinespace[1.5pt]
In-context learning & A procedure that gives a pretrained generative model a small number of task examples inside the prompt, followed by a new question, so that the model answers without any gradient updates to its parameters. & 3.0 & \textbf{0.49} & 0.72 & 50 \\\addlinespace[1.5pt]
Low-Rank Adaptation & A fine-tuning method that adds to each frozen dense weight matrix the product of two trainable low-rank matrices, so that only these small matrices are updated. & \textbf{21.1} & \textbf{2.09} & 2.18 & 152 \\\addlinespace[1.5pt]
Chain-of-thought prompting & Eliciting intermediate reasoning steps from a language model before its final answer, for example by asking it to think step by step. & \textbf{4.6} & \textbf{0.78} & 0.99 & 69 \\\addlinespace[1.5pt]
Latent diffusion model & A text-to-image generative model that runs a denoising diffusion process in the latent space of a pre-trained autoencoder and conditions the denoising network on text embeddings through cross-attention. & \textbf{3.5} & \textbf{0.64} & 0.89 & 62 \\\addlinespace[1.5pt]
Instruction tuning & A finetuning procedure that trains a pretrained language model on a mixture of many datasets whose examples are phrased as natural language instructions, so that the model learns to follow instructions and generalize to unseen tasks. & \textbf{24.2} & \textbf{0.49} & 0.49 & 34 \\\addlinespace[1.5pt]
Score Distillation Sampling & A sampling approach that optimizes the parameters of a differentiable image generator so that its renderings receive low loss under a frozen diffusion model, using the diffusion model's noise predictions as the update direction without backpropagating through the diffusion model. & \textbf{9.2} & \textbf{0.43} & 0.47 & 33 \\\addlinespace[1.5pt]
Stable Diffusion & A diffusion-based text-to-image generation model that synthesizes images conditioned on natural language descriptions. & \textbf{21.4} & \textbf{0.43} & 0.43 & 30 \\\addlinespace[1.5pt]
ControlNet & A neural network architecture that adds trainable conditioning branches to a pretrained diffusion model, connected to its spatial layers through residual connections. & \textbf{17.3} & 0.34 & 0.34 & 24 \\\addlinespace[1.5pt]
Denoising diffusion implicit model inversion & A deterministic procedure that maps a video to its latent noise by running a denoising diffusion implicit model process in the forward direction, so that the latent can be denoised again under a new condition. & \textbf{16.6} & 0.33 & 0.33 & 23 \\\addlinespace[1.5pt]
\midrule
\rowcolor{gray!15}\multicolumn{6}{c}{\textit{ICLR 2025 (13 tools, $N = 10{,}742$ papers)}} \\
\midrule
Rotary Position Embedding & A positional encoding that rotates query and key vectors by position-dependent angles before their dot products are computed. & 2.0 & \textbf{0.41} & 0.81 & 87 \\\addlinespace[1.5pt]
Two-stage training & A training procedure that first trains only the encoder to classify downsampled regions of the input and then appends the decoder and trains the full network for pixel-wise labeling. & 1.4 & \textbf{0.40} & 1.33 & 143 \\\addlinespace[1.5pt]
Direct Preference Optimization & A method that trains a policy directly on pairwise preference data with a classification-style loss relative to a reference policy, without training a separate reward model. & \textbf{5.8} & \textbf{1.27} & 1.53 & 164 \\\addlinespace[1.5pt]
3D Gaussian Splatting & An explicit scene representation that models a scene as a set of anisotropic 3D Gaussians parameterized by positions, covariances, colors and opacities, which are projected onto the image plane and blended with point-based volume rendering. & \textbf{13.3} & \textbf{0.80} & 0.86 & 92 \\\addlinespace[1.5pt]
Mamba & A selective state space model that discretizes a continuous-time state space equation, makes its parameters dependent on the input so it can selectively retain or forget information, and uses a parallel scan to compute the recurrence efficiently with linear complexity. & \textbf{15.8} & \textbf{0.54} & 0.57 & 61 \\\addlinespace[1.5pt]
Kolmogorov-Arnold Network & A neural network architecture that replaces the fixed activation functions on nodes and the scalar weights on edges with learnable univariate functions placed on the edges. & \textbf{16.3} & 0.22 & 0.22 & 24 \\\addlinespace[1.5pt]
Iterative Direct Preference Optimization & A preference alignment procedure that trains a model directly on pairs of preferred and dispreferred responses against a reference policy, repeated over several rounds with the updated model becoming the starting checkpoint for the next round. & \textbf{12.4} & 0.17 & 0.17 & 18 \\\addlinespace[1.5pt]
SwiGLU feed-forward network & A feed-forward network that combines three linear mappings to modulate high-dimensional features. & \textbf{7.4} & 0.23 & 0.26 & 28 \\\addlinespace[1.5pt]
Selective state space model & A state space sequence model whose parameters vary with the input, making it time-varying and no longer equivalent to a global convolution. & \textbf{7.1} & 0.22 & 0.25 & 27 \\\addlinespace[1.5pt]
Flow matching & A training objective for generative flow networks that makes the incoming flow to each internal state equal its outgoing flow, approximated by a learned edge flow model. & \textbf{4.6} & 0.26 & 0.33 & 35 \\\addlinespace[1.5pt]
LLM judge & A language model used to compare a free-form model response against a ground truth answer and label it as correct or incorrect. & \textbf{4.4} & 0.22 & 0.28 & 30 \\\addlinespace[1.5pt]
Key-value cache & A mechanism that stores the attention keys and values of previously processed prompt prefixes so they do not need to be recomputed for later prompts that share the same prefix. & \textbf{4.4} & 0.22 & 0.28 & 30 \\\addlinespace[1.5pt]
Sparse autoencoder & An autoencoder trained to reconstruct its input while an additional penalty pushes the average activation of its hidden units toward a small target value, producing sparse hidden representations. & \textbf{4.0} & 0.28 & 0.36 & 39 \\\addlinespace[1.5pt]
\midrule
\rowcolor{gray!15}\multicolumn{6}{c}{\textit{ICLR 2026 (30 tools, $N = 18{,}010$ papers)}} \\
\midrule
Flow matching & A training objective for generative flow networks that makes the incoming flow to each internal state equal its outgoing flow, approximated by a learned edge flow model. & 1.8 & \textbf{0.52} & 1.13 & 203 \\\addlinespace[1.5pt]
Group Relative Policy Optimization & A policy gradient method that uses the reward of each sampled response directly as its advantage, without a learned critic. & \textbf{136.2} & \textbf{5.62} & 5.65 & 1018 \\\addlinespace[1.5pt]
Format reward & A binary reward that assigns a positive value only when an output satisfies all predefined structural constraints on its tags and their nesting and order, and a negative value otherwise. & \textbf{121.1} & \textbf{1.12} & 1.12 & 202 \\\addlinespace[1.5pt]
Clipped surrogate objective & A policy optimization objective that clips the ratio between the new and old policy probabilities of an action to a fixed interval, limiting how far a single update can move the policy. & \textbf{7.8} & \textbf{0.70} & 0.79 & 142 \\\addlinespace[1.5pt]
Reinforcement learning with verifiable rewards & A reinforcement learning paradigm in which the reward is computed by a rule that can be checked automatically, rather than by a learned reward model. & \textbf{62.0} & \textbf{0.57} & 0.57 & 103 \\\addlinespace[1.5pt]
Group-relative advantage & An advantage estimate that subtracts the mean reward of a group of sampled responses to the same prompt and divides by the group's standard deviation of rewards. & \textbf{47.1} & \textbf{0.43} & 0.43 & 78 \\\addlinespace[1.5pt]
Composite reward & A weighted sum of the intra-document reward and the inter-document reward, with a mixing parameter controlling their relative contributions. & \textbf{6.4} & \textbf{0.43} & 0.50 & 90 \\\addlinespace[1.5pt]
Cold-start supervised fine-tuning & An initial supervised training stage that teaches a model to produce reasoning, summaries and embeddings using query-target pairs augmented with chain-of-thought annotations. & \textbf{39.4} & 0.36 & 0.36 & 65 \\\addlinespace[1.5pt]
Clipped surrogate objective with KL regularization & A policy optimization objective that limits how far the updated policy's probability ratio can move from the old policy by clipping it, and penalizes divergence from a reference policy with a Kullback-Leibler term. & \textbf{23.9} & 0.22 & 0.22 & 39 \\\addlinespace[1.5pt]
Decoupled Clip and Dynamic Sampling Policy Optimization & A reinforcement learning algorithm that uses group-normalized advantages, decoupled clipping bounds on the importance-sampling ratio, and filtering of groups whose rewards are uniformly zero or uniformly one. & \textbf{19.1} & 0.17 & 0.17 & 31 \\\addlinespace[1.5pt]
Rule-based outcome reward & A set of task-specific functions that score a model output by comparing it with the ground-truth answer, using exact match for numerical answers, choice match for multiple-choice answers, negative word error rate for optical character recognition, and averaged ROUGE scores for free-form text. & \textbf{16.7} & 0.15 & 0.15 & 27 \\\addlinespace[1.5pt]
Format and accuracy reward & A rule-based reward that grants credit when the output contains the required reasoning and answer tags and additional credit when the extracted answer matches the ground truth. & \textbf{16.1} & 0.14 & 0.14 & 26 \\\addlinespace[1.5pt]
Verifiable reward & A reward computed automatically by executing a model's output and comparing the result with ground-truth values, so that no human judgment is required. & \textbf{15.5} & 0.14 & 0.14 & 25 \\\addlinespace[1.5pt]
Muon optimizer & An optimizer for matrix-valued neural network parameters that accumulates a momentum of the gradient and updates the weights with an orthogonalized version of that momentum. & \textbf{14.9} & 0.13 & 0.13 & 24 \\\addlinespace[1.5pt]
Outcome reward & A reward given only at the end of a generated sequence, depending on whether the complete sequence is a valid solution. & \textbf{12.5} & 0.11 & 0.11 & 20 \\\addlinespace[1.5pt]
Model Context Protocol & A protocol that standardizes communication between an agent client and tool servers so that tools can be plugged in, replaced or extended without changing the agents. & \textbf{11.9} & 0.11 & 0.11 & 19 \\\addlinespace[1.5pt]
Exact-match reward & A reward function equal to the micro F1 score computed with exact matching between predicted entities and ground truth entities. & \textbf{11.9} & 0.11 & 0.11 & 19 \\\addlinespace[1.5pt]
Accuracy reward & A terminal reward equal to the negative mean squared error between the one-hot ground truth label and the predicted probability distribution, computed once after the walk finishes and shared by all modules. & \textbf{19.4} & 0.35 & 0.36 & 64 \\\addlinespace[1.5pt]
Iterative refinement loop & A self-verification cycle in which a language model analyses failing unit test results and revises the tool code and tests until all tests pass. & \textbf{11.3} & 0.10 & 0.10 & 18 \\\addlinespace[1.5pt]
Clip-Higher & An asymmetric clipping mechanism in the proximal policy optimization objective that permits larger upward probability changes than downward changes for the policy ratio. & \textbf{11.3} & 0.10 & 0.10 & 18 \\\addlinespace[1.5pt]
KL-free policy optimization & Training without a Kullback-Leibler divergence penalty between the current policy and a frozen reference model, so the policy is not constrained to remain close to its initial distribution. & \textbf{11.3} & 0.10 & 0.10 & 18 \\\addlinespace[1.5pt]
Gated fusion & A mechanism that computes sigmoid gates from the concatenation of the preliminary output and each memory output and adds the gated memory outputs to the preliminary output. & \textbf{10.1} & 0.17 & 0.18 & 33 \\\addlinespace[1.5pt]
Answer reward & A reward given to a generated rationale based on the average predicted probability that the reasoning module assigns to the ground-truth answer when conditioned on that rationale. & \textbf{10.1} & 0.17 & 0.18 & 33 \\\addlinespace[1.5pt]
Intersection over Union & A measure of overlap between two regions equal to the area of their intersection divided by the area of their union. & \textbf{6.9} & 0.11 & 0.12 & 22 \\\addlinespace[1.5pt]
Dense Prediction Transformer decoder & A multi-scale convolutional decoder that reassembles tokens into feature maps of several resolutions, progressively upsamples and fuses them, and outputs a full-resolution dense prediction. & \textbf{6.9} & 0.11 & 0.12 & 22 \\\addlinespace[1.5pt]
Multimodal Diffusion Transformer & A diffusion transformer that concatenates text, image and latent tokens into a single sequence processed jointly by self-attention, enabling cross-modal interaction without extra modules. & \textbf{9.7} & 0.20 & 0.22 & 39 \\\addlinespace[1.5pt]
Two-stage training curriculum & A training schedule in which the network first learns generalizable features on a mix of all labeled real-world and synthetic datasets, and then is refined only on synthetic datasets with pixel-accurate ground truth using additional derivative losses to sharpen boundaries. & \textbf{7.2} & 0.18 & 0.19 & 35 \\\addlinespace[1.5pt]
Jacobian-vector product & The product of the Jacobian matrix of a function with a vector, which gives the directional derivative of the function's output along that vector without forming the full Jacobian. & \textbf{6.2} & 0.15 & 0.17 & 30 \\\addlinespace[1.5pt]
Rule-based reward & A reward computed from how well predicted instances conform to prior rules about shape, position or size, which does not need to be differentiable. & \textbf{7.3} & 0.14 & 0.16 & 29 \\\addlinespace[1.5pt]
Newton-Schulz iteration & An iterative scheme that approximates the matrix square root using only repeated matrix-matrix products. & \textbf{7.0} & 0.14 & 0.16 & 28 \\\addlinespace[1.5pt]
\midrule
\rowcolor{gray!15}\multicolumn{6}{c}{\textit{ICLR 2027 (94 tools, $N = 39{,}827$ papers)}} \\
\midrule
Low-Rank Adaptation & A fine-tuning method that adds to each frozen dense weight matrix the product of two trainable low-rank matrices, so that only these small matrices are updated. & 1.1 & \textbf{0.57} & 5.92 & 2358 \\\addlinespace[1.5pt]
Stop-gradient operation & An operation that treats its input as a constant during gradient-based optimization so that no gradient flows back through it. & \textbf{2.5} & \textbf{1.47} & 2.44 & 970 \\\addlinespace[1.5pt]
On-policy distillation & A distillation strategy in which training sequences are sampled online from the student model itself, so that the teacher and student are compared on the student's own outputs to reduce exposure bias. & \textbf{72.5} & \textbf{1.19} & 1.21 & 480 \\\addlinespace[1.5pt]
Holm correction & A step-down procedure that controls the family-wise error rate across several hypothesis tests. & \textbf{12.4} & \textbf{0.53} & 0.57 & 228 \\\addlinespace[1.5pt]
Paired bootstrap resampling & A resampling procedure that repeatedly draws test examples with replacement on paired results from two arms to estimate an interval for their difference. & \textbf{79.6} & \textbf{0.44} & 0.44 & 175 \\\addlinespace[1.5pt]
Harness & A deterministic environment that maintains the state of a task, applies each action chosen by a model, propagates constraints, and stores the search history needed for backtracking. & \textbf{32.6} & 0.18 & 0.18 & 71 \\\addlinespace[1.5pt]
Two one-sided tests for equivalence & A procedure that tests whether a difference lies inside a pre-specified equivalence margin by checking that both one-sided tests reject a difference at or beyond either margin bound. & \textbf{30.3} & 0.17 & 0.17 & 66 \\\addlinespace[1.5pt]
Norm-matched random direction control & A control intervention that applies a random direction at the same layer and the same magnitude as the tested direction to separate effects due to direction from effects due to intervention size. & \textbf{27.6} & 0.15 & 0.15 & 60 \\\addlinespace[1.5pt]
Reverse Kullback-Leibler on-policy distillation & A training procedure that samples responses from the student and minimizes the reverse Kullback-Leibler divergence between the student's next-token distribution and the teacher's distribution at each sampled prefix. & \textbf{26.2} & 0.14 & 0.14 & 57 \\\addlinespace[1.5pt]
Task-cluster bootstrap & A resampling procedure that draws whole tasks rather than individual rollouts so that repeated rollouts from the same task are not treated as independent. & \textbf{25.8} & 0.14 & 0.14 & 56 \\\addlinespace[1.5pt]
Sign-flip permutation test & A nonparametric test that randomly flips the signs of paired per-subject differences to build a null distribution for the mean difference. & \textbf{24.0} & 0.13 & 0.13 & 52 \\\addlinespace[1.5pt]
Jacobian lens & A layerwise method that maps intermediate representations of a model to a vocabulary-indexed space of tokens the model is poised to verbalize. & \textbf{23.5} & 0.13 & 0.13 & 51 \\\addlinespace[1.5pt]
Sketched Isotropic Gaussian Regularization & A regularizer that pushes the empirical distribution of latent states toward a standard isotropic Gaussian by matching characteristic functions. & \textbf{23.1} & 0.13 & 0.13 & 50 \\\addlinespace[1.5pt]
Question-cluster bootstrap & A resampling method that resamples each question together with all of its seeds to account for the dependence between runs of the same question. & \textbf{19.9} & 0.11 & 0.11 & 43 \\\addlinespace[1.5pt]
World Action Model & A generative model that defines a joint distribution over future robot action and state trajectories conditioned on the current observation and action context, typically parameterized with conditional flow matching. & \textbf{15.8} & 0.09 & 0.09 & 34 \\\addlinespace[1.5pt]
Zero-initialized output layer & An initialization scheme that sets the weights of the final layer of a neural network to zero while randomly initializing the other layers, so that the network can be accurately approximated by its linearized counterpart. & \textbf{14.9} & 0.08 & 0.08 & 32 \\\addlinespace[1.5pt]
Shuffled-label control & A control experiment in which the training labels are randomly permuted so that the resulting classifier carries no real information, used to test whether an observed relation depends on the true labels. & \textbf{14.9} & 0.08 & 0.08 & 32 \\\addlinespace[1.5pt]
Bounded residual correction & A learned correction branch that predicts an adjustment to the default logits and limits each adjustment to a fixed range using a hyperbolic tangent, so that the correction cannot freely overwrite the default. & \textbf{14.9} & 0.08 & 0.08 & 32 \\\addlinespace[1.5pt]
Multi-teacher on-policy distillation & A fusion paradigm that trains a student model on its own sampled responses while minimizing the reverse Kullback-Leibler divergence to the domain-specific expert teacher for each prompt's domain. & \textbf{14.5} & 0.08 & 0.08 & 31 \\\addlinespace[1.5pt]
Evidence ledger & A record of admitted evidence that stores each item's identifier, source, temporal scope, and field-level decisions, from which the answer draws its factual content. & \textbf{14.5} & 0.08 & 0.08 & 31 \\\addlinespace[1.5pt]
Exact sign-flip test & A nonparametric significance test that assesses whether the rank changes across datasets are systematic by randomly flipping the signs of the paired changes over all possible assignments. & \textbf{14.0} & 0.08 & 0.08 & 30 \\\addlinespace[1.5pt]
Hierarchical bootstrap & A resampling procedure that draws panels with replacement and then origins within each panel to produce uncertainty intervals for summary statistics. & \textbf{13.1} & 0.07 & 0.07 & 28 \\\addlinespace[1.5pt]
Token-level Jensen-Shannon divergence distillation & A loss that measures the symmetric divergence between the student's and the teacher's next-token predictive distributions at each position of a student-generated trajectory, with the teacher kept frozen and only the student updated. & \textbf{13.1} & 0.07 & 0.07 & 28 \\\addlinespace[1.5pt]
Paired cluster bootstrap & A resampling procedure that draws whole groups of images with replacement, keeping all experimental conditions for each drawn group, to estimate confidence intervals for paired differences. & \textbf{12.7} & 0.07 & 0.07 & 27 \\\addlinespace[1.5pt]
Supervised fine-tuning on teacher trajectories & Training of a language model with a standard next-token objective on serialized interaction trajectories, including tool calls and observations, produced by a teacher model and filtered by answer correctness and valid tool-call formats. & \textbf{12.2} & 0.07 & 0.07 & 26 \\\addlinespace[1.5pt]
Interaction contrast & The difference between two effects, here the grouped-minus-permuted effect for the Top retained set minus the same effect for the Bottom retained set. & \textbf{12.2} & 0.07 & 0.07 & 26 \\\addlinespace[1.5pt]
SIGReg & An anti-collapse regularizer that projects a batch of embeddings onto random unit directions and penalizes deviations of each projected distribution from a univariate standard normal, driving the embedding distribution toward an isotropic Gaussian. & \textbf{12.2} & 0.07 & 0.07 & 26 \\\addlinespace[1.5pt]
Reference regularization & A penalty on the divergence between the trained policy and a frozen reference model. & \textbf{11.8} & 0.06 & 0.06 & 25 \\\addlinespace[1.5pt]
CUDA Graphs & A mechanism that records a sequence of GPU kernel launches into a static graph that can be replayed, reducing CPU kernel launch overhead. & \textbf{11.8} & 0.06 & 0.06 & 25 \\\addlinespace[1.5pt]
Reliability gate & A weight that combines a unit's counter-context stability and visual specificity and discounts it by the unit's direct exposure to the edited region. & \textbf{11.8} & 0.06 & 0.06 & 25 \\\addlinespace[1.5pt]
Privileged on-policy distillation & An on-policy distillation variant in which the student input is unchanged while the teacher receives additional privileged information, such as a reference answer and explanation, that is available only during training. & \textbf{11.8} & 0.06 & 0.06 & 25 \\\addlinespace[1.5pt]
Sampled-token on-policy distillation & A distillation procedure that uses the difference between teacher and student log-probabilities at student-sampled tokens as a per-token coefficient on the student's log-likelihood, computed on trajectories generated by the student. & \textbf{11.8} & 0.06 & 0.06 & 25 \\\addlinespace[1.5pt]
Distillation advantage & The difference between a teacher's log-probability and the student's log-probability of a sampled token, indicating whether the teacher considers that token more likely than the student does. & \textbf{11.3} & 0.06 & 0.06 & 24 \\\addlinespace[1.5pt]
Prompt-cluster bootstrap & A resampling procedure that draws clusters of repeated evaluation rows that share a clean prompt together to produce confidence intervals that respect within-prompt dependence. & \textbf{11.3} & 0.06 & 0.06 & 24 \\\addlinespace[1.5pt]
Full-Vocabulary Reverse KL Divergence & A divergence measured from the student distribution to the teacher distribution, computed over the entire vocabulary, which is mode-seeking and penalizes the student for spreading probability mass onto tokens the teacher does not favor. & \textbf{10.9} & 0.06 & 0.06 & 23 \\\addlinespace[1.5pt]
Readout & An operation such as mean-pooling or max-pooling that aggregates node or token embeddings into a single vector representation. & \textbf{10.4} & 0.06 & 0.06 & 22 \\\addlinespace[1.5pt]
Abstention & A rule under which the classifier declines to output a prediction unless the lower bound on the top class probability exceeds one half with high confidence. & \textbf{10.4} & 0.06 & 0.06 & 22 \\\addlinespace[1.5pt]
Replay verification & A check that re-executes a recorded winning trajectory to confirm it still succeeds before its rules and skills are admitted to memory, and that re-executes transplanted skills in the target game. & \textbf{10.4} & 0.06 & 0.06 & 22 \\\addlinespace[1.5pt]
Evidence gate & A decision rule that accepts or rejects candidate evidence and commits an update to a persistent state variable only when the evidence is judged sufficient. & \textbf{9.9} & 0.05 & 0.05 & 21 \\\addlinespace[1.5pt]
Epps-Pulley statistic & A test statistic that measures how far an empirical one-dimensional distribution deviates from a target distribution by comparing their characteristic functions. & \textbf{9.9} & 0.05 & 0.05 & 21 \\\addlinespace[1.5pt]
Trajectory distillation & Training a student model on complete interaction trajectories produced by a stronger teacher model, including its reasoning, tool requests, returned observations, revisions and final outputs. & \textbf{9.5} & 0.05 & 0.05 & 20 \\\addlinespace[1.5pt]
Crossed bootstrap & A resampling procedure that resamples evaluation items within each domain and control identities within each extraction row, using the same resample across shared columns, to estimate uncertainty of crossed contrasts. & \textbf{9.5} & 0.05 & 0.05 & 20 \\\addlinespace[1.5pt]
Task contract & A fixed specification of observed context, perturbation descriptors, response targets, data-partition protocol, and evaluation functional that remains unchanged throughout a search trajectory. & \textbf{9.5} & 0.05 & 0.05 & 20 \\\addlinespace[1.5pt]
Latent prediction loss & A training loss equal to the average distance between the latent end state predicted by multiplying the channel matrix with the latent action and the true latent end state, which enforces the Gaussian linear channel structure in latent space. & \textbf{9.0} & 0.05 & 0.05 & 19 \\\addlinespace[1.5pt]
Depth Anything 3 & A pretrained geometry model that estimates depth from images, here run with known camera poses and a small window of frames to produce local depth estimates. & \textbf{9.0} & 0.05 & 0.05 & 19 \\\addlinespace[1.5pt]
Provenance tracking & The storage of links from each derived memory record to the specific source turns and evidence spans that support it. & \textbf{9.0} & 0.05 & 0.05 & 19 \\\addlinespace[1.5pt]
Hierarchical paired bootstrap & A resampling procedure that resamples tasks and then matched seeds within them to estimate the uncertainty of paired performance differences. & \textbf{9.0} & 0.05 & 0.05 & 19 \\\addlinespace[1.5pt]
Drifting model & A one-step generative modeling paradigm that trains a pushforward generator with a drifting field so that samples are produced directly from prior noise without iterative inference-time trajectories. & \textbf{9.0} & 0.05 & 0.05 & 19 \\\addlinespace[1.5pt]
Histogram gradient boosting & An ensemble of decision trees fit sequentially to loss gradients, in which continuous features are discretized into histogram bins before tree construction. & \textbf{9.0} & 0.05 & 0.05 & 19 \\\addlinespace[1.5pt]
Self-rollout training & A training regime in which the student generates its outputs chunk by chunk with its own sampler and conditions on its previously generated chunks, rather than on ground-truth prefixes. & \textbf{9.0} & 0.05 & 0.05 & 19 \\\addlinespace[1.5pt]
Beta posterior estimation & A Bayesian method that starts from a uniform Beta prior and updates its parameters with counts of successes and failures to obtain a posterior mean. & \textbf{8.6} & 0.05 & 0.05 & 18 \\\addlinespace[1.5pt]
Reward-decoupled normalization & A normalization that standardizes each reward signal independently within a group of candidate rollouts before the signals are combined into a single advantage. & \textbf{8.6} & 0.05 & 0.05 & 18 \\\addlinespace[1.5pt]
Clipped forward Kullback-Leibler objective & A per-token forward divergence between teacher and student distributions in which each vocabulary item's positive contribution is capped at a fixed threshold, so that the loss can become negative when the student moves away from the teacher. & \textbf{8.6} & 0.05 & 0.05 & 18 \\\addlinespace[1.5pt]
Zero-initialized residual head & A residual prediction layer whose weights start at zero, so that the refinement initially outputs no correction and the initial disparity is passed through unchanged. & \textbf{8.6} & 0.05 & 0.05 & 18 \\\addlinespace[1.5pt]
Privileged teacher & A supervising model with access to the ground-truth answer and the step context that monitors each action and intervenes only when necessary. & \textbf{14.5} & 0.15 & 0.16 & 63 \\\addlinespace[1.5pt]
Ridge regression probe & A linear regression model with an L2 penalty that predicts the residual from normalized input history and is used to estimate which residual patterns are predictable. & \textbf{11.1} & 0.11 & 0.12 & 48 \\\addlinespace[1.5pt]
Exact McNemar test & A test on paired binary outcomes that compares the discordant pairs, here episodes fixed and episodes broken by a treatment. & \textbf{16.3} & 0.20 & 0.21 & 83 \\\addlinespace[1.5pt]
Frozen teacher & A privileged centralized policy whose parameters are fixed after training and which is used only to construct training targets. & \textbf{9.0} & 0.09 & 0.10 & 39 \\\addlinespace[1.5pt]
Zero-initialized gate & An initialization of the gate with zero weights and a negative bias so that every gate channel starts at a small uniform value, preserving the pretrained RGB behavior at the start of training. & \textbf{7.7} & 0.08 & 0.08 & 33 \\\addlinespace[1.5pt]
Selection regret & The reference strength given up by deploying an evaluator's pick instead of the reference's best policy, which is zero when the two agree. & \textbf{7.0} & 0.07 & 0.08 & 30 \\\addlinespace[1.5pt]
Smooth absolute-error loss & A regression loss that is quadratic for small errors and linear for large errors, making it less sensitive to outliers. & \textbf{6.8} & 0.07 & 0.07 & 29 \\\addlinespace[1.5pt]
Skill library & A collection of trained skills, each stored with a text description, that accumulates across tasks and is provided to a language model so that existing skills can be reused for new tasks. & \textbf{8.4} & 0.13 & 0.14 & 55 \\\addlinespace[1.5pt]
Stochastic rounding & A rounding scheme that rounds a value to one of its two neighboring integers with a probability equal to its fractional distance from the lower integer, so that the expected rounded value equals the original value. & \textbf{6.1} & 0.06 & 0.07 & 26 \\\addlinespace[1.5pt]
Rao-Blackwellization & A variance reduction technique that replaces a Monte Carlo estimate with its conditional expectation given a subset of variables, which never increases variance. & \textbf{5.9} & 0.06 & 0.06 & 25 \\\addlinespace[1.5pt]
Recursive self-improvement & A process in which a system iteratively updates itself so that it becomes more efficient and effective at achieving its predefined goals. & \textbf{5.7} & 0.05 & 0.06 & 24 \\\addlinespace[1.5pt]
DiffusionNFT & A reinforcement learning method for diffusion models that updates the generator using reward feedback on its generated samples. & \textbf{9.1} & 0.10 & 0.12 & 46 \\\addlinespace[1.5pt]
Clean-image prediction & A parameterization in which the network directly outputs the clean image and the velocity is derived from that output. & \textbf{5.2} & 0.05 & 0.06 & 22 \\\addlinespace[1.5pt]
Cross-entropy method & A derivative-free optimization algorithm that repeatedly samples candidates from a distribution, keeps the top-ranked candidates, and refits the distribution to them. & \textbf{8.1} & 0.28 & 0.31 & 125 \\\addlinespace[1.5pt]
Learned-query attention pooling & A pooling operation in which a trainable query vector attends over all atoms of a graph to produce a single global embedding. & \textbf{7.2} & 0.11 & 0.12 & 47 \\\addlinespace[1.5pt]
Frozen protein language model embeddings & Fixed per-residue embeddings taken from the last layer of a pretrained protein language model (Evolutionary Scale Modeling) whose weights are not updated during training. & \textbf{4.7} & 0.04 & 0.05 & 20 \\\addlinespace[1.5pt]
Privileged information & Auxiliary information that is available only during the training phase and is not required at test time. & \textbf{5.9} & 0.11 & 0.13 & 51 \\\addlinespace[1.5pt]
Cluster bootstrap & A resampling procedure that draws whole clusters, such as model-depth-behavior cells or blocks, with replacement to estimate confidence intervals while respecting within-cluster dependence. & \textbf{6.7} & 0.14 & 0.16 & 63 \\\addlinespace[1.5pt]
Projected sign-gradient ascent & An iterative optimization that moves each input in the direction of the sign of the objective gradient and then projects the result back onto a feasible perturbation set bounded by an infinity-norm budget. & \textbf{5.8} & 0.06 & 0.07 & 29 \\\addlinespace[1.5pt]
Forward Kullback-Leibler divergence with top-k support & A divergence measure taken from the teacher to the student, computed over only the k most probable tokens, used as an alternative dense distillation objective. & \textbf{5.8} & 0.06 & 0.07 & 29 \\\addlinespace[1.5pt]
Stop-gradient target & A target branch whose gradients are blocked so that the target values are not updated by the training loss. & \textbf{5.6} & 0.06 & 0.07 & 28 \\\addlinespace[1.5pt]
Horvitz-Thompson estimator & An estimator that weights each observation by the inverse of its inclusion probability so that sample averages give unbiased estimates of population quantities. & \textbf{4.8} & 0.06 & 0.08 & 31 \\\addlinespace[1.5pt]
Covariance shrinkage & A regularization technique that stabilizes a covariance estimate against singularity by adding scaled terms for the average diagonal variance and the average off-diagonal covariance. & \textbf{4.6} & 0.08 & 0.10 & 40 \\\addlinespace[1.5pt]
Asymmetric attention mask & An attention mask over joint tokens that lets noisy-image queries attend to all token groups, restricts condition queries to condition keys, and blocks text and source queries from attending to condition keys. & \textbf{4.7} & 0.06 & 0.08 & 30 \\\addlinespace[1.5pt]
Length-normalized log-probability & A sequence log-likelihood divided by the number of tokens in the sequence, which removes the need for a frozen reference model in the preference objective. & \textbf{3.9} & 0.05 & 0.06 & 25 \\\addlinespace[1.5pt]
Action-conditioned world model & A generative model that predicts future image frames from a reference image, recent frames and a chunk of actions, and is used as a frozen simulator for imagined rollouts. & \textbf{5.1} & 0.05 & 0.06 & 25 \\\addlinespace[1.5pt]
Directional ablation & An intervention that removes the component of every activation along a fixed unit direction, applied before and after every transformer block during prefill and generation. & \textbf{4.5} & 0.06 & 0.07 & 29 \\\addlinespace[1.5pt]
Reverse Kullback-Leibler divergence & The Kullback-Leibler divergence with the order of its two distributions swapped, used here as the induced privacy metric. & \textbf{4.9} & 0.38 & 0.46 & 185 \\\addlinespace[1.5pt]
Model predictive control & A control strategy that repeatedly solves a model-based optimization problem over a receding horizon, executes only the first resulting control, and then re-plans at the next timestep. & \textbf{4.7} & 0.21 & 0.26 & 102 \\\addlinespace[1.5pt]
Clopper-Pearson interval & An exact confidence interval for the success probability of a Bernoulli variable, whose endpoints are obtained from the tail probabilities of the Binomial distribution and are equivalently quantiles of Beta distributions. & \textbf{4.1} & 0.16 & 0.20 & 81 \\\addlinespace[1.5pt]
Forward Kullback-Leibler divergence distillation & A knowledge distillation loss that measures the forward Kullback-Leibler divergence between the output distribution of a teacher model and that of a student model. & \textbf{4.1} & 0.16 & 0.21 & 84 \\\addlinespace[1.5pt]
Joint-embedding predictive architecture & A self-supervised framework that learns by predicting or matching the embeddings of related views or inputs, rather than reconstructing raw inputs. & \textbf{4.2} & 0.24 & 0.31 & 124 \\\addlinespace[1.5pt]
Variance-covariance regularization & A regularizer that keeps each feature dimension's variance above a threshold and decorrelates different feature dimensions by penalizing off-diagonal covariance entries. & \textbf{3.5} & 0.09 & 0.11 & 45 \\\addlinespace[1.5pt]
Euler sampler & A numerical ODE solver that generates samples by stepping through the diffusion trajectory in a fixed number of steps. & \textbf{3.9} & 0.16 & 0.22 & 86 \\\addlinespace[1.5pt]
Effective sample size & A measure of how many effectively independent samples remain under non-uniform importance weights, computed from the sum of the weights and the sum of their squares, that lies between one and the number of samples. & \textbf{3.8} & 0.11 & 0.15 & 61 \\\addlinespace[1.5pt]
Privileged self-distillation & A training approach in which a teacher model that has access to additional information unavailable to the student supervises the student, with both sharing the same model architecture. & \textbf{3.7} & 0.10 & 0.14 & 54 \\\addlinespace[1.5pt]
Frozen visual encoder & A pre-trained vision encoder whose weights are kept fixed during policy training so that its visual features generalize across environments. & \textbf{3.4} & 0.16 & 0.23 & 91 \\\addlinespace[1.5pt]
Activation patching & A causal intervention that saves the activations of a network run on a source input and substitutes some of them into a run on a target input, in order to measure which components cause a difference in behavior. & \textbf{3.1} & 0.34 & 0.50 & 199 \\\addlinespace[1.5pt]
Benjamini-Hochberg procedure & A multiple-testing correction that controls the false discovery rate of a set of p values. & \textbf{3.0} & 0.22 & 0.33 & 131 \\\addlinespace[1.5pt]
Smooth L1 loss & A loss that is quadratic for small differences and linear for large differences, which reduces sensitivity to outlier predictions. & \textbf{3.0} & 0.24 & 0.36 & 144 \\\addlinespace[1.5pt]
\end{longtable}
}

\subsection{Non-attributable excess tools}\label{app:excess-outside}

\begin{figure}[h]
  \centering
  \includegraphics[width=\textwidth]{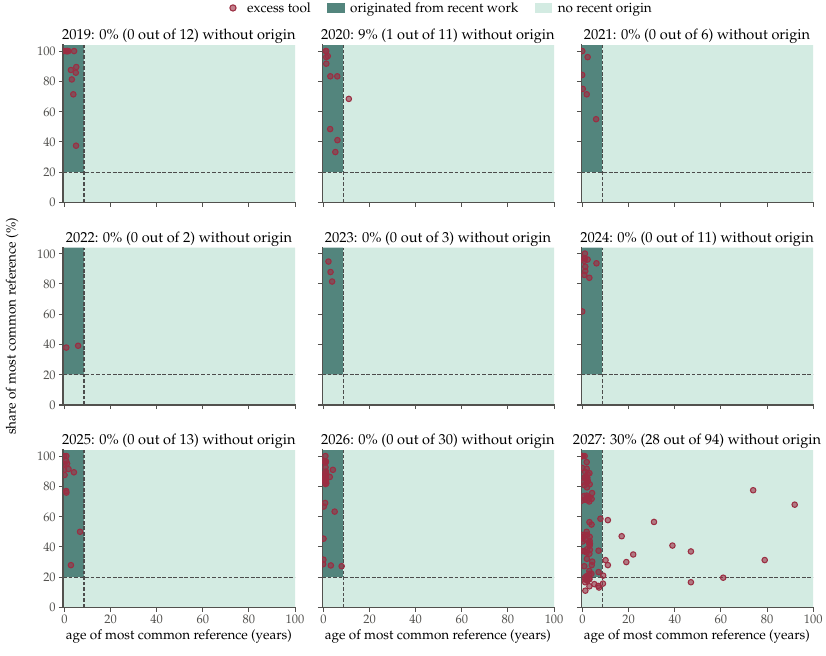}
  \caption{Share of a tool's papers citing its most common reference, plotted against the age of that reference. Each dot is an excess tool. Before 2027, nearly all excess tools trace back to recent, widely cited work (dark green: share $\geq 20\%$ and age $\leq 8$ years), with only one exception. In 2027, 28 of 94 excess tools have no such origin (light green).}
  \label{fig:origin-years}
\end{figure}

As discussed in \Cref{sec:tracing_origin}, we separate research trends from LLM-suggested tools by checking whether a tool traces back to a common recent reference. For each excess tool (\Cref{app:excess-selection}), we take its most common reference, the work cited by the largest number of the tool's papers, and characterize it by two quantities: its \emph{share}, the fraction of the tool's papers that cite it, and its \emph{age}, the submission year (the conference year minus one, e.g., 2026 for ICLR 2027) minus its publication year. \Cref{fig:origin-years} plots share against age for every year from 2019 to 2027. Until 2026, only one excess tool (t-distributed stochastic neighbor embedding in 2020) falls outside the quadrant of recent ($\leq 8$ years), widely shared ($\geq 20\%$) references; in 2027, 28 of 94 do. \Cref{tab:excess-tools-outside} lists all non-attributable excess tools in 2027, along with their most common references. Of these 28 tools, 16 relate to statistical inference, and the remaining 12 are broader mathematical or deep learning tools. In many cases, the most common reference is even unrelated to the tool itself and is simply a paper cited widely across all submissions, whether or not they use the tool, such as the Qwen technical report or the Adam optimizer paper. This supports our conclusion that no single paper drove the excess use of these tools this year. 

\FloatBarrier
{\scriptsize\setlength{\tabcolsep}{3pt}\renewcommand{\arraystretch}{1.1}
\setlength{\LTcapwidth}{\textwidth}
\begin{longtable}{>{\raggedright\arraybackslash}p{0.25\textwidth}|r|r|>{\raggedright\arraybackslash}p{0.603\textwidth}}
\caption{Excess tools outside the quadrant of recent, widely shared references: the share of the tool's papers citing its most shared reference (Share) is below 20\,\% or that reference is older than 8 years (Age: submission year, i.e., the conference year minus one, minus the reference's publication year). Bold: age of 9 years or more, share below 20\,\%. Sorted by year, then by share (descending). Only tools with at least 5 papers with a reference list.}\label{tab:excess-tools-outside}\\
\toprule
Tool & Age & Share & Most shared reference \\
\midrule
\endfirsthead
\toprule
Tool & Age & Share & Most shared reference \\
\midrule
\endhead
\bottomrule
\endfoot
\bottomrule
\endlastfoot
Horvitz-Thompson estimator & \textbf{74} & 77.4\,\% & Horvitz, 1952, ``A generalization of sampling without replacement from a finite universe'' \\[2pt]
Clopper-Pearson interval & \textbf{92} & 67.9\,\% & Clopper, 1934, ``The use of confidence or fiducial limits illustrated in the case of the binomial'' \\[2pt]
Stochastic rounding & \textbf{11} & 57.7\,\% & Gupta, 2015, ``Deep learning with limited numerical precision'' \\[2pt]
Benjamini-Hochberg procedure & \textbf{31} & 56.5\,\% & Benjamini, 1995, ``Controlling the false discovery rate: A practical and powerful approach to multiple testing'' \\[2pt]
Privileged information & \textbf{17} & 47.1\,\% & Vapnik, 2009, ``A new learning paradigm: Learning using privileged information'' \\[2pt]
Two one-sided tests for equivalence & \textbf{39} & 40.9\,\% & Schuirmann, 1987, ``A comparison of the two one-sided tests procedure and the power approach for assessing the equivalence of average bioavailability'' \\[2pt]
Holm correction & \textbf{47} & 37.0\,\% & Holm, 1979, ``A simple sequentially rejective multiple test procedure'' \\[2pt]
Covariance shrinkage & \textbf{22} & 35.0\,\% & Ledoit, 2004, ``A well-conditioned estimator for large-dimensional covariance matrices'' \\[2pt]
Exact McNemar test & \textbf{79} & 31.3\,\% & Mcnemar, 1947, ``Note on the sampling error of the difference between correlated proportions or percentages'' \\[2pt]
Ridge regression probe & \textbf{10} & 31.2\,\% & Alain, 2016, ``Understanding intermediate layers using linear classifier probes'' \\[2pt]
Crossed bootstrap & \textbf{19} & 30.0\,\% & Owen, 2007, ``The pigeonhole bootstrap'' \\[2pt]
Rao-Blackwellization & \textbf{11} & 28.0\,\% & Kingma, 2015, ``Adam: A method for stochastic optimization'' \\[2pt]
Hierarchical paired bootstrap & \textbf{9} & 21.1\,\% & Guo, 2017, ``On calibration of modern neural networks'' \\[2pt]
Effective sample size & \textbf{61} & \textbf{19.7\,\%} & Kish, 1965, ``Survey Sampling'' \\[2pt]
Interaction contrast & 2 & \textbf{19.2\,\%} & Liu, 2024, ``Lost in the middle: How language models use long contexts'' \\[2pt]
Zero-initialized output layer & 3 & \textbf{18.8\,\%} & Lipman, 2023, ``Flow matching for generative modeling'' \\[2pt]
Bounded residual correction & 3 & \textbf{18.8\,\%} & Nie, 2023, ``A time series is worth 64 words: Long-term forecasting with transformers'' \\[2pt]
Paired cluster bootstrap & 1 & \textbf{18.5\,\%} & Yang, 2025, ``Qwen3 technical report'' \\[2pt]
Abstention & 2 & \textbf{18.2\,\%} & Yang, 2024, ``Qwen2.5 technical report'' \\[2pt]
Sign-flip permutation test & 2 & \textbf{17.6\,\%} & Yang, 2024, ``Qwen2.5 technical report'' \\[2pt]
Exact sign-flip test & \textbf{47} & \textbf{16.7\,\%} & Holm, 1979, ``A simple sequentially rejective multiple test procedure'' \\[2pt]
Selection regret & 1 & \textbf{16.7\,\%} & Yang, 2025, ``Qwen3 technical report'' \\[2pt]
Histogram gradient boosting & \textbf{9} & \textbf{15.8\,\%} & Guo, 2017, ``On calibration of modern neural networks'' \\[2pt]
Paired bootstrap resampling & 5 & \textbf{15.4\,\%} & Cobbe, 2021, ``Training verifiers to solve math word problems'' \\[2pt]
Hierarchical bootstrap & 7 & \textbf{14.3\,\%} & Hewitt, 2019, ``Designing and interpreting probes with control tasks'' \\[2pt]
Stop-gradient operation & 3 & \textbf{14.0\,\%} & Lipman, 2023, ``Flow matching for generative modeling'' \\[2pt]
Smooth L1 loss & 7 & \textbf{13.2\,\%} & Loshchilov, 2019, ``Decoupled weight decay regularization'' \\[2pt]
Cluster bootstrap & 1 & \textbf{11.1\,\%} & Yang, 2025, ``Qwen3 technical report'' \\[2pt]
\end{longtable}
}

\FloatBarrier
\section{Excess vocabulary}\label{app:excess-vocabulary}

The excess tools of the main text rely on an LLM that extracts each paper's tools and on an embedding model that merges tools referred to by different names. To verify that our findings are not an artifact of this pipeline, we repeat the excess analysis on a purely text-based representation, without any model in the loop: we extract all words and phrases from the papers' main texts and compute the excess gap and excess ratio for every term, as~\citet{kobak2025delving} do for biomedical abstracts.

\paragraph{Set-up} We use the main text of all 98{,}657 ICLR 2017--2027 submissions. The text is lowercased and split into tokens.  Since many AI-related terms are multi-word phrases such as ``gradient descent'', we learn multi-word phrases with the gensim library (NPMI scoring, threshold 0.5, minimum count 5) in four rounds, each round merging adjacent tokens or phrases from the previous round. We keep every term that occurs in at least 5 papers, which yields a vocabulary of 232{,}694 terms, 17{,}629 of them multi-word. One aim of this section is to reproduce the results of \citet{kobak2025delving} on the impact of LLMs on the raw vocabulary. We therefore follow their two-year extrapolation horizon, $q_t = p_{t-2} + 2\max(0, p_{t-2} - p_{t-3})$, and their smoothed frequencies $(a+1)/(N_t+1)$, where $a$ is the number of the $N_t$ papers of year $t$ containing the term. We annotate the top 500 excess terms per year into \emph{style} and \emph{content} terms with Claude Sonnet 5.5. We further annotate the content terms in a second stage into \emph{model}, \emph{dataset}, \emph{other AI} (methods, tasks, paradigms, metrics, and other AI-related terms), or \emph{non-AI} content terms. On 100 hand-labeled terms, the first stage agrees with a human annotator in 84\% of cases ($\kappa = 0.61$), and the second stage in 72\% of the terms both call content ($\kappa = 0.64$).

\begin{figure}[!htb]
  \centering
  \includegraphics[width=\textwidth]{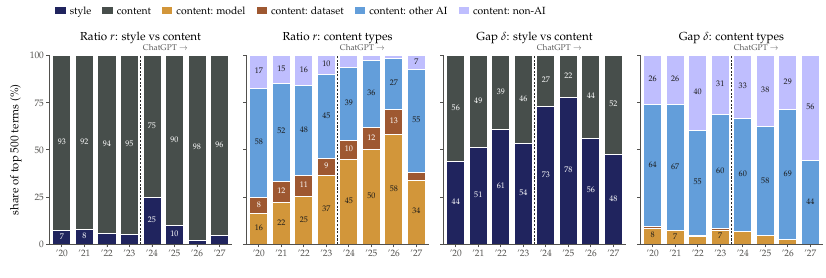}
  \caption{Labels of the top 500 terms by excess ratio $r$ (left two panels) and excess gap $\delta$ (right two panels) per ICLR year. The release of ChatGPT led to an increase in style words by both ratio and gap in 2024 and 2025. In 2027, the trend breaks a second time: among the content terms with the largest excess ratio, the share of models falls from 58\% to 34\%, while other AI terms, among them the vocabulary of statistical inference, rise from 27\% to 55\%.}
  \label{fig:vocab-shares}
\end{figure}

\begin{figure}[p]
  \centering
  \includegraphics[width=0.8\textwidth]{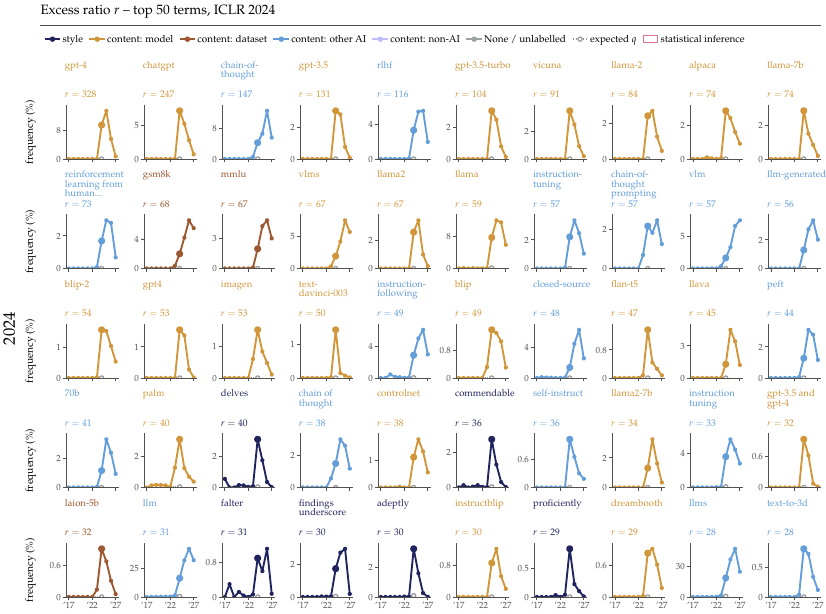}
  \vspace{2pt}
  \includegraphics[width=0.8\textwidth]{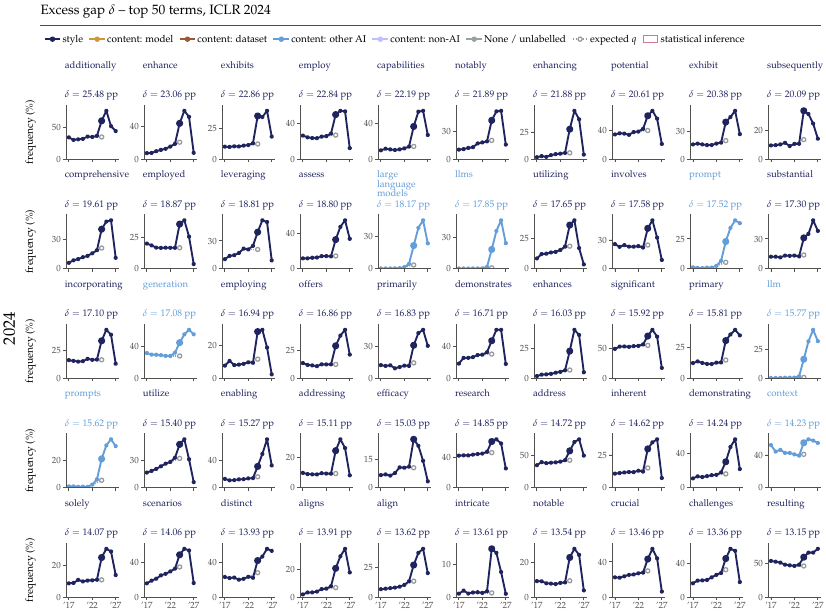}
  \caption{Top 50 terms by excess ratio $r$ (top) and excess gap $\delta$ (bottom) in ICLR 2024, ordered by rank from left to right and top to bottom. Each panel shows the share of papers containing the term from 2017 to 2027 (solid line) and the share expected from a linear extrapolation of 2021 and 2022 (gray dotted line, open circle). The large dot marks the reference year 2024.}
  \label{fig:vocab-top-2024}
\end{figure}

\begin{figure}[p]
  \centering
  \includegraphics[width=0.8\textwidth]{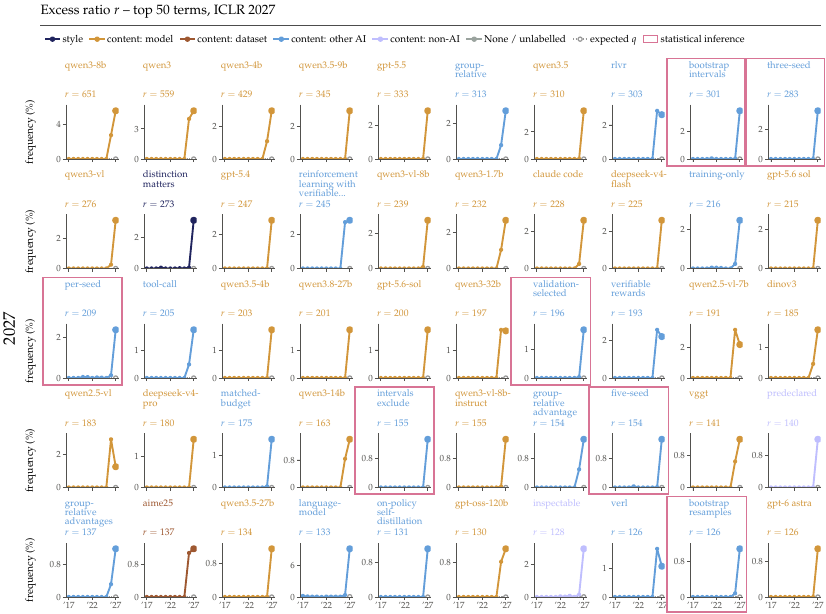}
  \vspace{2pt}
  \includegraphics[width=0.8\textwidth]{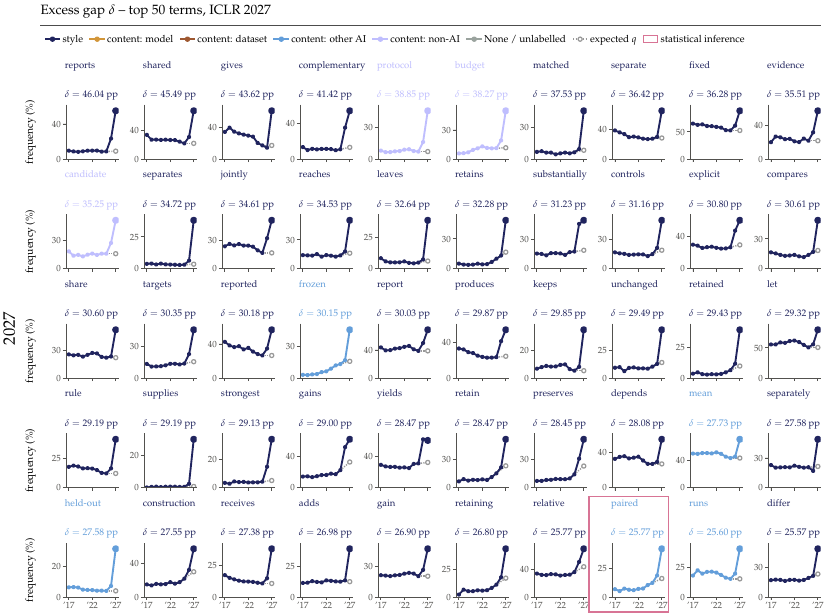}
  \caption{Top 50 terms by excess ratio $r$ (top) and excess gap $\delta$ (bottom) in ICLR 2027, as in \Cref{fig:vocab-top-2024}; the expected share extrapolates from 2024 and 2025. In 2027, statistical inference terms (pink frames) are among the excess vocabulary.}
  \label{fig:vocab-top-2027}
\end{figure}

\paragraph{The excess vocabulary rediscovers typical LLM style words, but these change over time} In ICLR 2024, the first cycle after the release of ChatGPT, we find the style words reported by~\citet{kobak2025delving} (\Cref{fig:vocab-top-2024}): 43 of the 50 terms with the largest excess gap are style words, led by \emph{additionally} ($\delta = 25.5$ pp), \emph{enhance}, \emph{notably}, \emph{intricate}, and \emph{crucial}, and the terms with the largest excess ratio include the infamous \emph{delves} ($r = 40$). Their curves also show that these words did not persist: \emph{delve} rose from 0.9\% of papers in 2023 to 8.5\% in 2024 and fell back to 0.1\% in 2027. In 2027, a new set of style words takes their place (\Cref{fig:vocab-top-2027}, bottom): 41 of the top 50 terms by excess gap are style words, such as \emph{reports} (9.6\% of papers in 2023, 55.0\% in 2027), \emph{gives}, \emph{complementary}, and \emph{retains}. Looking at the share of style words versus content terms among the top 500 terms of every year (\Cref{fig:vocab-shares}) shows how ChatGPT changed scientific writing. Ranked by excess ratio, style words made up at most 8\% of the top 500 before ChatGPT, and their share then more than tripled to 25\% by 2027. Ranked by excess gap, the trend is the same: their share rises from 44--61\% in 2020--2023 to 73\% in 2024 and 78\% in 2025.

\paragraph{The excess ratio typically reveals new models and, in 2027, statistical methods} The terms with the largest excess ratio are mostly names of models that had just been released, and that therefore did not appear in any earlier paper (\Cref{fig:vocab-top-2024,fig:vocab-top-2027}, top): in 2024, 24 of the top 50 are models such as \emph{gpt-4}, \emph{chatgpt}, \emph{llama-2}, and \emph{vicuna}; in 2027, 27 of the top 50 are models such as \emph{qwen3-8b} ($r = 651$), \emph{qwen3.5-9b}, \emph{gpt-5.5}, \emph{deepseek-v4-flash}, and \emph{claude code}. Besides models, the 2027 lists contain vocabulary of statistical inference (pink frames in \Cref{fig:vocab-top-2027}): \emph{bootstrap intervals} ($r = 301$), \emph{three-seed} ($r = 283$), \emph{per-seed}, \emph{validation-selected}, \emph{intervals exclude}, \emph{five-seed}, and \emph{bootstrap resamples}, and \emph{paired} among the top 50 by excess gap. Within the top 100 by excess ratio, we also find the specific multiple-testing correction and the McNemar test of \Cref{sec:stat-inference}: \emph{holm-adjusted} (rank 60, $r = 113$), \emph{exact mcnemar} (rank 66, $r = 111$), and \emph{holm correction} (rank 90, $r = 91$). Looking at the share of the different content categories reveals a second break: the influence of LLMs on the choice of methods (\Cref{fig:vocab-shares}). Models make up a growing share of the content terms with the largest excess ratio, from 16\% in 2020 to 58\% in 2026. In 2027, this upward trend ends: the share of models drops to 34\%, while the share of other AI terms (e.g., statistical vocabulary) more than doubles from 27\% to 55\%. The vocabulary analysis thus confirms our main result: in 2027, statistical inference procedures such as Holm correction spike as steeply as newly released models (cf.\ \Cref{fig:excess-top}).

\end{document}